\documentclass[10pt,twocolumn,letterpaper]{article}

\usepackage{wacv}              % To produce the CAMERA-READY version

\usepackage{makecell}
\usepackage{multirow}
\usepackage[accsupp]{axessibility}
\usepackage{xcolor}
\usepackage{tcolorbox}
\tcbuselibrary{skins, listings, breakable}

\newcommand{\revise}[1]{{#1}}
\newcommand{\airevise}[1]{\textcolor{black}{#1}}

\newcommand{\parag}[1]{\vspace{-3mm}\paragraph{#1}}

\definecolor{wacvblue}{rgb}{0.21,0.49,0.74}
\usepackage[pagebackref,breaklinks,colorlinks,allcolors=wacvblue]{hyperref}
\usepackage{orcidlink}
\def\wacvPaperID{1734} % *** Enter the WACV Paper ID here
\def\confName{WACV}
\def\confYear{2027}

\title{Multi-Object Vector Sketch Animation via Occlusion Resolution and Motion Planning Choreography}

\author {
    Hien Trinh\orcidlink{0009-0006-0396-7219}\textsuperscript{\rm 1, 2},
        Trung-Nghia Le\orcidlink{0000-0002-7363-2610}\textsuperscript{\rm 1, 2}\thanks{Corresponding author}\\
    \\
    \textsuperscript{\rm 1} University of Science, Ho Chi Minh City, Vietnam\\
    \textsuperscript{\rm 2} Vietnam National University, Ho Chi Minh City, Vietnam\\
    {\tt\small 23120254@student.hcmus.edu.vn, ltnghia@fit.hcmus.edu.vn}\\
    \\ [1mm]
\textbf{Project page: \url{https://actrinh.github.io/OmniScribble}}
}

\begin{document}
\maketitle

\begin{abstract}
\revise{
Automatically animating multi-object vector sketches requires simultaneously understanding scene structure, resolving occlusions, and synthesizing coordinated object motions. \airevise{Building on SDS-based sketch animation and recent automatic multi-object motion planning, we present OmniScribble, a fully automatic framework that focuses on two difficulties these methods leave open: recovering occluded geometry and stabilizing continuous vector motion. Given a multi-object vector sketch, vision-language models identify participating objects, localize them via grid-based spatial reasoning, and generate object-specific motion descriptions.} An occlusion-aware reconstruction restores incomplete objects before a diffusion-guided vector optimization synthesizes temporally smooth animations using hybrid Bernstein-Fourier trajectory modeling and motion regularization. \airevise{We also introduce a benchmark of 60 new multi-object vector sketches, which we evaluate together with 60 sketches from an existing benchmark. Experiments and a user study show that OmniScribble produces animations that are preferred over prior methods.}
}
\end{abstract}

\begin{figure*}[t!]
    \centering
    \includegraphics[width=\linewidth]{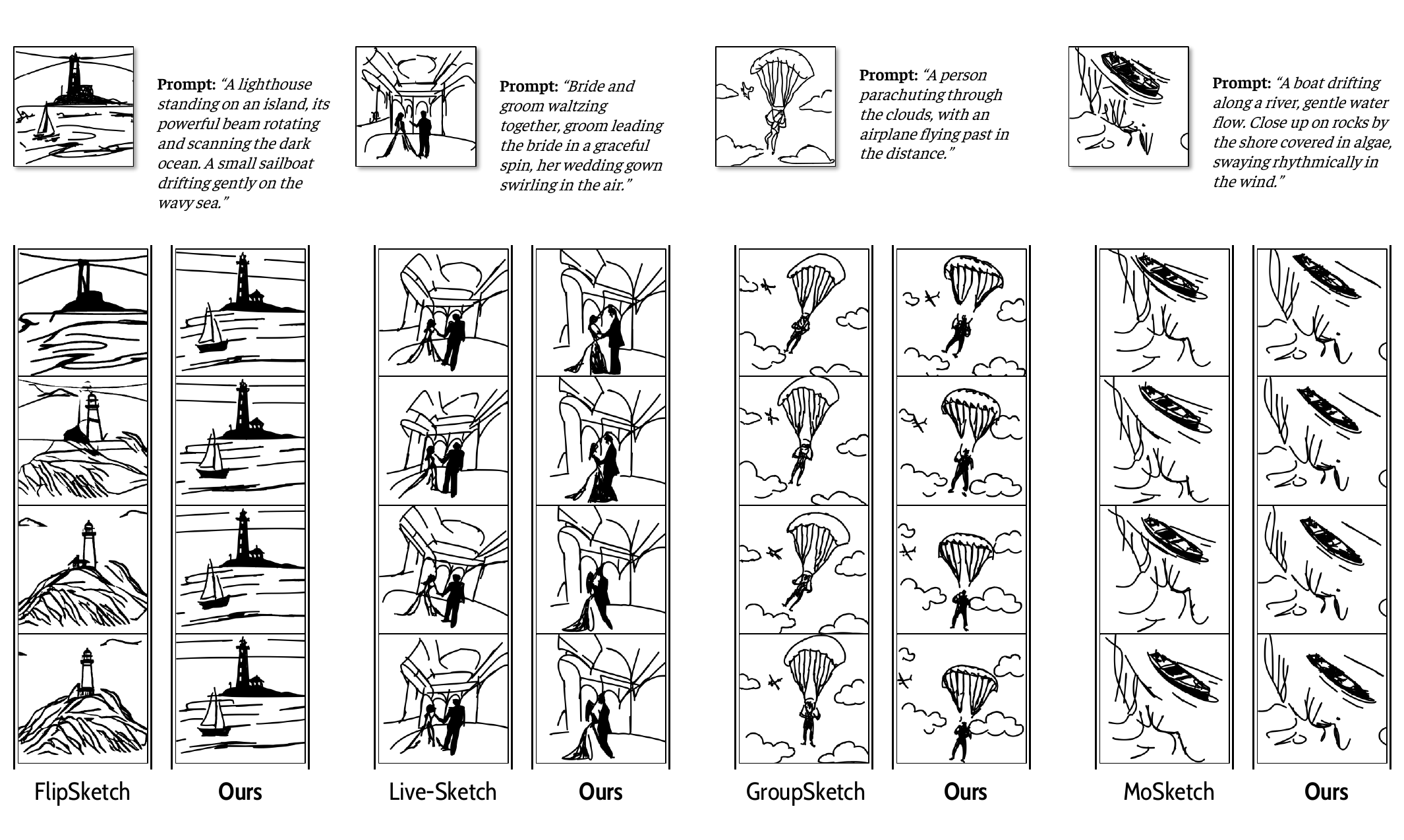}
    \vspace{-10mm}
    \caption{OmniScribble generates smooth and coordinated animations for complex multi-object vector sketches. \airevise{Prior approaches can exhibit motion jitter, object interference, or missing geometry of occluded objects, and some require manual object grouping or per-object prompts. Our method automatically infers object motions, completes occluded objects, and synthesizes temporally stable motions while preserving the original vector appearance.}}
    % \caption{\textbf{Overview of OmniScribble.} Given a multi-object vector sketch, the proposed framework first reconstructs complete object layers through instruction-conditioned scene reasoning, object localization, and occlusion-aware completion. The reconstructed layers are then animated using diffusion-guided vector optimization with hybrid Bernstein-Fourier trajectory modeling and motion smoothing regularization, producing temporally coherent animations while preserving the original vector appearance.}
    \label{fig:teaser}
    \vspace{-5mm}
\end{figure*}

\section{Introduction}
\label{sec:intro}

% Free-hand sketching is a fundamental cognitive tool for expressing  abstract ideas and visual narratives. From children's scribbles to  professional storyboards, vector sketches capture intent and  composition in a uniquely expressive form~\cite{mcghee1993visual}. 
% Yet bringing these static drawings to life remains a significant  technical challenge: transforming a multi-object sketch into a  coherent, temporally consistent animation requires decomposing  overlapping geometry, inferring object-level motion semantics, and  maintaining the original artistic identity throughout the sequence.

\revise{Free-hand sketching is one of the most intuitive forms of visual communication, allowing people to rapidly express ideas, depict stories, and describe interactions using only sparse vector strokes. With the emergence of powerful text-to-video (T2V) diffusion models~\cite{blattmann2023align,ho2022video}, an increasingly compelling goal is to automatically transform such static sketches into vivid animations from natural language. \airevise{Live-Sketch~\cite{Gal_2024_CVPR} introduced this task of text-driven vector sketch animation, optimizing stroke trajectories with a video Score Distillation Sampling (SDS) loss~\cite{poole2022dreamfusion} distilled from a pretrained T2V model, and subsequent work has shown promising results for animating individual sketch objects in both the vector~\cite{Gal_2024_CVPR} and raster~\cite{bandyopadhyay2025flipsketch} domains.} However, real-world sketches rarely depict isolated subjects. Instead, they often consist of multiple interacting objects with overlapping strokes, ambiguous ownership, and partial occlusions, making automatic animation more challenging.} 

% \revise{Recent sketch animation methods leverage motion priors distilled from pretrained T2V diffusion models~\cite{wang2023modelscope} to bypass manual keyframing. Prior methods~\cite{Gal_2024_CVPR, bandyopadhyay2025flipsketch}, achieve impressive results on single-object sketches by directly optimizing vector strokes under diffusion guidance. However, these methods implicitly assume that the animated object is already known and spatially isolated. Consequently, they cannot reliably handle multi-object scenes where stroke ownership is ambiguous and object interactions are intertwined. Recent methods partially extend sketch animation to multiple objects~\cite{liu2025multi,liang2025multi}, but still rely on users to manually decompose the scene and provide individual motion prompts for every object. Such manual intervention scales poorly with scene complexity and fundamentally limits the practicality of automatic sketch animation.}

Recent sketch animation methods leverage pretrained T2V diffusion models~\cite{wang2023modelscope} to reduce manual keyframing. Live-Sketch~\cite{Gal_2024_CVPR} optimizes vector strokes for single-object animation by directly optimizing vector strokes under SDS guidance, while FlipSketch~\cite{bandyopadhyay2025flipsketch} generates raster animations from a single drawing. However, extending these methods to multi-object scenes remains challenging~\cite{liu2025multi,liang2025multi}. MoSketch~\cite{liu2025multi} addresses this through LLM-based scene decomposition and motion planning with SDS-based trajectory optimization. Nevertheless, automatic decomposition alone does not resolve the structural and temporal challenges that arise when background objects contain incomplete geometry, while diffusion-guided optimization can introduce temporal instability and motion artifacts.

% \revise{The difficulty stems from the fact that multi-object sketch animation is not merely a motion generation problem, but a scene understanding problem. Before motion can be synthesized, the system must identify which objects participate in the described interaction, disentangle overlapping strokes into individual instances, reconstruct structures hidden by occlusions, and infer semantically consistent motions from a single scene-level instruction. This gives rise to three tightly coupled challenges: (1) \textit{instance decomposition}, separating objects from ambiguous stroke configurations; (2) \textit{occlusion resolution}, restoring missing geometry to ensure structurally complete objects; and (3) \textit{instruction-conditioned motion planning}, generating coordinated, physically plausible object motions without manual per-object prompting. Since these components are highly interdependent, errors in object decomposition propagate to motion planning, while incomplete geometry inevitably leads to implausible animation artifacts. Existing methods either address them independently or rely on manual user intervention, preventing fully automatic animation of complex multi-object sketches.}

\textcolor{black}{These observations suggest that multi-object sketch animation is a problem of recovering and maintaining a coherent scene representation that goes beyond motion generation alone. Given a multi-object sketch, the system must identify participating objects, separate their vector representations, recover occluded geometry, and synthesize coordinated motions while preserving object identity. This leads to three coupled challenges: (1) \textit{instance decomposition}, identifying and separating objects from ambiguous stroke configurations; (2) \textit{occlusion-aware reconstruction}, restoring missing geometry before animation; and (3) \textit{stable motion optimization}, generating temporally coherent object trajectories without introducing excessive drift or deformation. While recent methods have made progress toward scene decomposition and motion planning, explicit occlusion reconstruction and stable continuous vector-motion optimization remain comparatively underexplored.}

% \revise{In this paper, we present \textbf{OmniScribble}, a fully automatic framework that unifies scene understanding and motion generation for multi-object vector sketch animation. Our key insight is that a Vision-Language Model (VLM) can serve as a unified scene reasoning engine rather than merely a motion prompt generator. Instead of asking users to provide object identities, spatial locations, and motion descriptions separately, OmniScribble infers all of these from the multi-object vector sketch. Specifically, in the Layer-Wise Object Reconstruction stage, the VLM identifies the participating objects, localizes them through a lightweight grid-based spatial reasoning strategy, and generates semantically consistent object-level motion descriptions. The resulting object decomposition further enables an occlusion-aware reconstruction stage that restores structurally incomplete objects before animation. In the Instruction-Conditioned Motion Generation stage, objects in the reconstructed scene are animated using a diffusion-guided vector optimization that combines hybrid Bernstein-Fourier trajectory modeling with SDS stabilization strategies~\cite{poole2022dreamfusion, wang2023prolificdreamer} to generate temporally smooth motions while preserving the original sketch appearance.}

\textcolor{black}{In this paper, we present \textbf{OmniScribble}, a framework for automatic multi-object vector sketch animation that builds upon recent advances while explicitly addressing these remaining limitations. \airevise{Following MoSketch~\cite{liu2025multi}, we use language models for scene decomposition and motion planning. Differently, we employ VLM-based grid reasoning instead of natural-image detectors to obtain independently manipulable object layers in the \textit{Layer-Wise Object Reconstruction} stage.} An occlusion-aware reconstruction module then restores structurally incomplete objects before animation, explicitly recovering geometry that is missing due to overlap. \airevise{In the \textit{Instruction-Conditioned Motion Generation} stage, the reconstructed objects are animated with the SDS-based vector optimization of Live-Sketch~\cite{Gal_2024_CVPR} and MoSketch~\cite{liu2025multi}, to which we add a hybrid Bernstein--Fourier parameterization of the non-rigid motion and stabilization terms motivated by known SDS failure modes~\cite{wang2023prolificdreamer,liang2024luciddreamer}, producing temporally smooth motions while preserving the original structure.}}

% \revise{Unlike previous approaches that treat object decomposition, localization, and motion specification as independent user-driven steps, OmniScribble formulates them as a unified instruction-conditioned reasoning problem. This unified design completely eliminates per-object manual prompting while remaining model-agnostic, requiring neither task-specific object detectors nor specialized training for sketch instance localization.}

\textcolor{black}{Without requiring manual layer assignment or per-object motion prompting, OmniScribble builds on existing automatic decomposition methods and focuses on reconstructing occluded objects and stabilizing continuous vector motions. This enables animation of substantially overlapping and interacting scenes while reducing artifacts caused by incomplete geometry and unstable optimization.}

\revise{
\airevise{We evaluate OmniScribble on 60 newly curated multi-object vector sketches and 60 MoSketch benchmark sketches~\cite{liu2025multi}.} \airevise{A user study shows that participants consistently prefer OmniScribble's animations, and automatic metrics are competitive or better}}\textcolor{black}{, showing that explicit treatment of occluded geometry and motion stability provides complementary benefits.}

\revise{
Our contributions are summarized as follows: 
\begin{color}{black}

\begin{itemize} 
\item \airevise{We present OmniScribble, an automatic multi-object vector sketch animation framework that builds on Live-Sketch~\cite{Gal_2024_CVPR} and MoSketch~\cite{liu2025multi} and replaces detector-based object localization with VLM grid-based spatial reasoning, which is more reliable on sketches than an open-vocabulary detector trained on natural images.}

\item We introduce an occlusion-aware reconstruction pipeline that restores
structurally incomplete sketch objects before animation, enabling robust motion
synthesis for scenes containing overlapping and partially occluded objects.

\item \airevise{We stabilize SDS-based vector animation with a hybrid Bernstein--Fourier parameterization, a reference-based drift penalty, and an acceleration regularizer.}

\item \airevise{We construct a benchmark of 60 new multi-object vector sketches, and demonstrate improvements through quantitative evaluation and a user study.}
\end{itemize}

\end{color}
}
\section{Related Work}

\subsection{\revise{Sketch Video Synthesis}}

% \subsection{\revise{Generative Sketch Video Synthesis}}

\revise{Raster sketch video synthesis can be viewed as an extension of image-to-video generation, where a sketch is treated as an image-conditioned input that can be animated by modern generative video models. Prior work~\cite{wang2023modelscope, xing2023dynamicrafter, yang2025cogvideox} has explored this direction by transferring motion priors from pretrained text-to-video diffusion models to sketch-like inputs, demonstrating that strong image priors can produce temporally coherent motion from a single visual prompt. Recently, FlipSketch~\cite{bandyopadhyay2025flipsketch} generates unconstrained raster animations from static drawings by iteratively refining noise from an inverted sketch and using a reference-frame mechanism to preserve visual integrity.}

% \subsection{\revise{Vector Video Synthesis}}

% A natural extension to animation, as adapted by previous works (e.g., LiveSketch AniClipart, FlexiClip), is to render images, one per time step, then render them as video frames.

\revise{DiffVG~\cite{li2020differentiable} enables differentiable optimization of SVG geometry and appearance from raster-domain objectives while preserving vector representations, but is limited to static images. Extending vector graphics to animation requires temporal coherence and stylistic consistency. Existing approaches address this problem by regularizing stroke evolution using scene representations inferred from videos, including explicit geometric reconstructions such as 3D point clouds~\cite{lee2025recovering} and motion-aware temporal correspondences~\cite{zheng2024sketch,zhu2025vector}. DMT~\cite{zhu2025vector} models stroke control points as continuous polynomial trajectories distilled from visual observations. However, these approaches often struggle with long sequences and complex non-rigid motions, leading to accumulated errors and reduced temporal consistency.}

\subsection{\revise{LLM-based Vector Animation}}

\revise{Recent research has explored the use of large multimodal language models (MLLMs) to animate vector graphics by exploiting the semantic structure of SVG representations. Decomate~\cite{park2025decomate} and Keyframer~\cite{tseng2024keyframer} introduce interactive co-creative pipelines in which a MLLM interprets SVG structure and converts natural-language motion instructions into editable animation code, enabling iterative refinement and user control. InternSVG~\cite{wang2025internsvg} extends this direction with a unified MLLM framework for SVG understanding, editing, and generation, supported by a large-scale dataset that covers both static graphics and dynamic animations. Beyond interactive design tools, VectorPrism~\cite{yun2026vector} adopts a zero-shot strategy by recovering semantic groups in SVGs and using an LLM-based planner to produce coherent motion for related elements. Complementing these methods, VAnim~\cite{liang2026vanim} emphasizes rendering-aware, structure-preserving vector animation, underscoring the importance of maintaining semantic and spatial organization during generation. 
Collectively, these methods demonstrate that SVGs are not merely geometric primitives but structured semantic representations that enable language-guided reasoning, motion planning, and controllable vector animation.}

% Vector Prism tackles animation more directly in a zero-shot pipeline: it uses VLM-based semantic parsing to recover meaningful groups in the input SVG, uses an LLM-driven planner to decide how those groups should move, and then generates CSS/HTML-based animation code so that semantically related elements are animated coherently.

\subsection{\revise{SDS-based Vector Animation}}

\revise{Score Distillation Sampling (SDS)~\cite{poole2022dreamfusion} is an optimization strategy that transfers guidance from a pretrained diffusion prior to a target representation, making it a natural bridge from text-conditioned generation to vector animation. \airevise{Live-Sketch~\cite{Gal_2024_CVPR} introduced text-driven vector sketch animation and the use of video SDS in this domain: it optimizes the control points of Bézier strokes through a neural displacement field with a local (non-rigid) path and a global path that predicts per-frame affine transforms, guided by a pretrained T2V model~\cite{wang2023modelscope}. MoSketch~\cite{liu2025multi} extends this formulation to multi-object scenes by automating scene decomposition and object-level motion planning with an LLM, converting the plans into keyframe trajectory priors, and optimizing motion in two stages: coarse rigid transforms followed by SDS refinement of control points.} GroupSketch~\cite{liang2025multi} further introduces user-defined element grouping and keyframes, generating trajectories by interpolation and refining them with a group-based displacement network. AniClipart~\cite{wu2025aniclipart} extends SDS-style guidance to clipart animation by combining Bézier-parameterized keypoint motion, video SDS, and differentiable as-rigid-as-possible deformation to preserve visual identity and shape rigidity. FlexiClip~\cite{khandelwal2025flexiclip} further improves locality preservation and temporal coherence through temporal Jacobians, probability-flow ODE modeling, and flow matching, addressing the motion drift and deformation artifacts that remain challenging for free-form character animation. LINRBridge~\cite{gao2025linr} introduces layered implicit neural representations to bridge vector graphics and video diffusion priors, using video SDS to inject motion constraints and then warping the vector graphic to produce smooth animation while retaining vector fidelity. More recently, LiveSVG~\cite{levy2026livesvg} pursues a zero-shot SVG animation pipeline that leverages video generation priors for multi-object content, offering a more robust alternative to methods that rely on manual keyframing or fragile optimization.}

\revise{
\airevise{OmniScribble directly builds on Live-Sketch~\cite{Gal_2024_CVPR}, from which it inherits the task formulation, the SDS objective, and on MoSketch~\cite{liu2025multi}, from which it inherits automatic LLM-based motion planning and keyframe trajectory priors. Our additions are VLM grid-based object localization, occlusion-aware completion of hidden geometry, and a stabilized motion parameterization. The latter relates to the polynomial trajectories of DMT~\cite{zhu2025vector} and the Bézier keypoint trajectories of AniClipart~\cite{wu2025aniclipart}; we combine such a smooth polynomial basis with a Fourier--residual basis and anneal between them during optimization.}
}

\section{Proposed Method}

\subsection{Overview}

\begin{figure*}[t!]
    \centering
    \includegraphics[width=\linewidth]{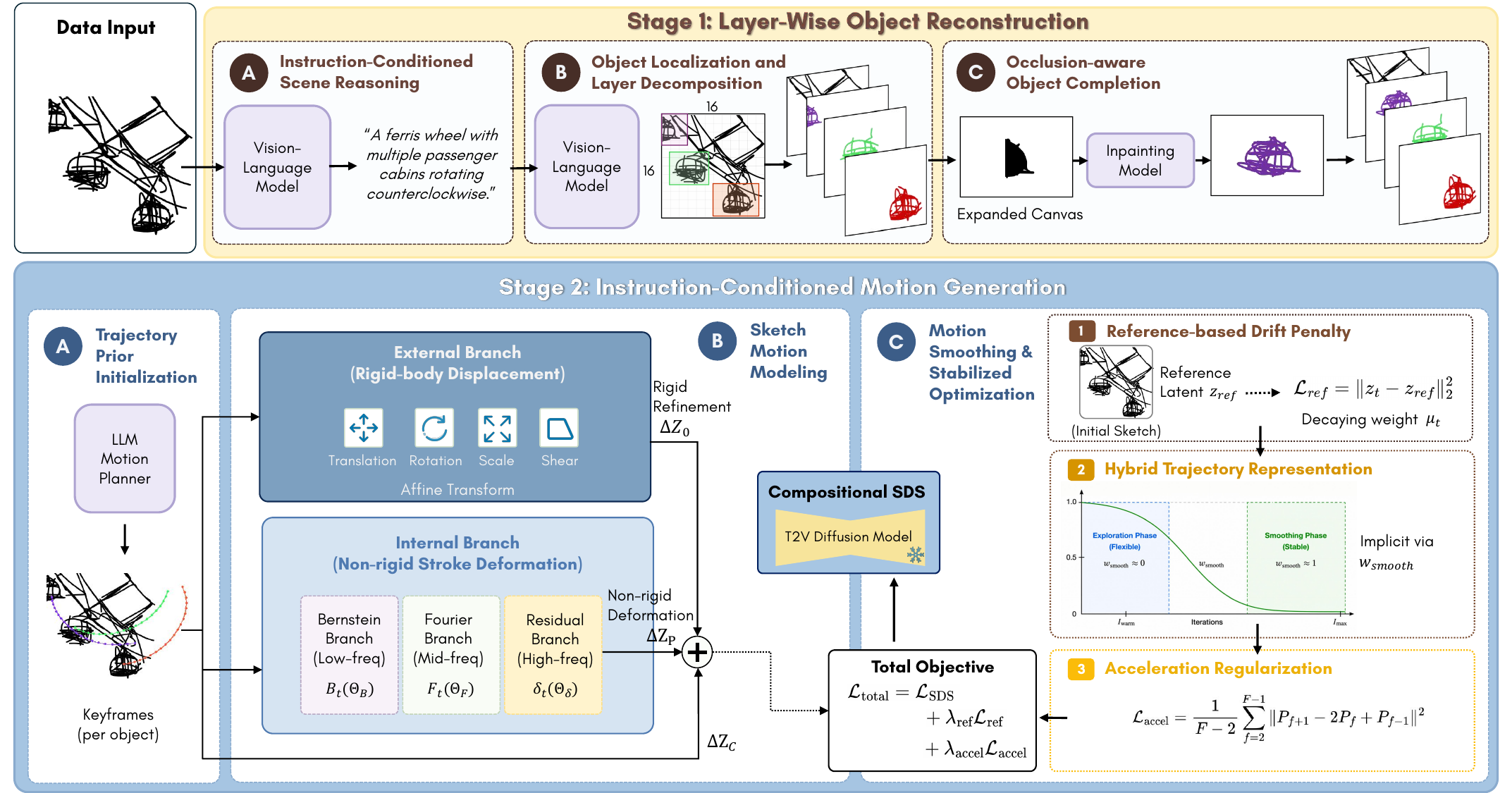}
    \caption{Overview of OmniScribble. 
    Given a multi-object vector sketch, the proposed framework first reconstructs complete object layers through instruction-conditioned scene reasoning, object localization, and occlusion-aware completion. The reconstructed layers are then animated using diffusion-guided vector optimization with hybrid Bernstein-Fourier trajectory modeling and motion smoothing regularization, producing temporally coherent animations while preserving the original vector appearance.}
    \label{fig:overview}
    \vspace{-3mm}
\end{figure*}

\revise{
Figure~\ref{fig:overview} illustrates the overall architecture of OmniScribble. Given a multi-object vector sketch, our framework generates a temporally coherent animation without requiring manual layer decomposition, per-object annotations, or motion prompts. \airevise{Like MoSketch~\cite{liu2025multi}, the pipeline decomposes the scene and plans object-level motion automatically; our additions are grid-based localization, occlusion-aware completion, and stabilized motion optimization.} OmniScribble first performs \textit{Layer-wise Object Reconstruction}, in which \airevise{VLMs identify} the participating objects, localizes their spatial extent, infers object-level motion descriptions, and reconstructs geometrically complete object layers through occlusion-aware completion. The reconstructed scene is then passed to \textit{Instruction-Conditioned Motion Generation}, which initializes object trajectories from the inferred motion plans and jointly optimizes rigid transformations and non-rigid stroke deformations under diffusion guidance. This two-stage framework enables coordinated multi-object animation while preserving the structural fidelity and vector identity of the original sketch.
}

\subsection{Layer-wise Object Reconstruction}
\label{sec:layer}
%%%%%%%%%%%%%%%%%%%%%%%%%%%%%%%%%%%%%%%%%%%%%%%%%%%

\revise{
Let $\hat{\mathcal{S}}$ denote the rasterized pixel-domain rendering of the input sketch $\mathcal{S}$, obtained by rendering all vector strokes onto a fixed-resolution canvas. While $\mathcal{S}$ is the authoritative representation used for stroke manipulation and output, $\hat{\mathcal{S}}$ serves as the visual input to all VLM-based reasoning steps throughout this section.
}

\revise{
Multi-object vector sketches present three compounding difficulties for direct animation: (i) strokes from different objects often overlap and exhibit ambiguous ownership; (ii) partially occluded objects are structurally incomplete; and (iii) a flat SVG representation provides no semantic grouping that can be directly consumed by a motion planner. To address these issues, we reconstruct the scene into a set of complete and independently manipulable object layers. The reconstruction process consists of three steps:
instruction-conditioned scene reasoning, object localization and layer decomposition, and occlusion-aware object completion.
}

% This section describes how OmniScribble resolves all three difficulties automatically, producing a set of complete, isolated object layers before any motion is applied.

%--------------------------------------------------
% \subsubsection{Instruction-Conditioned Prompt Generation}
\subsubsection{Instruction-Conditioned Scene Reasoning}
\label{sec:prompt}
%--------------------------------------------------

\revise{
\airevise{Rather than requiring the user to manually author a motion prompt for each object, OmniScribble derives all necessary semantic information from the rasterized scene sketch $\hat{\mathcal{S}}$ in two steps handled by two VLMs. First, a prompting model $\text{VLM}_{p}$ synthesizes a globally coherent motion prompt $\mathcal{P}$. Second, a decomposition model $\text{VLM}_{d}$ splits $\mathcal{P}$ into $K$ atomic motion descriptions, each paired with the set of objects that participate in that motion:}
}

% (i) synthesizing a unified, globally coherent motion prompt $\mathcal{P}$ that describes the overall scene dynamics, and (ii) decomposing $\mathcal{P}$ into per-motion descriptions, each paired with the set of objects that participate in that motion. Formally:

\airevise{
\begin{equation}
\begin{aligned}
    \mathcal{P} &= \text{VLM}_{p}\!\left(\hat{\mathcal{S}},\ \mathcal{I}_{p}\right),\\
    \{(d_k,\ \mathcal{O}_k)\}_{k=1}^{K} &= \text{VLM}_{d}\!\left(\hat{\mathcal{S}},\ \mathcal{P},\ \mathcal{I}_{d}\right),
\end{aligned}
\end{equation}
where $\mathcal{I}_{p}$ and $\mathcal{I}_{d}$ are fixed textual instruction templates (provided in the supplementary material, not user input), $\mathcal{P}$ is the generated global motion prompt, $K$ is the number of distinct motion groups inferred from context, $d_k$ is a natural-language description of the $k$-th motion, and $\mathcal{O}_k = \{o_k^1, o_k^2, \ldots\}$ is the set of sketch objects assigned to that motion. We use Gemini 3.5 Flash~\cite{google2026gemini35} as $\text{VLM}_{p}$ and Gemma-4-12B~\cite{google2026gemma4} as $\text{VLM}_{d}$ (Sec.~\ref{sec:implement}).
}
\revise{
A key property of this design is implicit relevance filtering. Objects absent from every $\mathcal{O}_k$ are naturally treated as static background elements, preventing the motion planner from assigning spurious trajectories to irrelevant scene components without requiring any manual annotation of object roles.
}

%--------------------------------------------------
% \subsubsection{Grid-based Object Localization and Segmentation}
\subsubsection{Object Localization and Layer Decomposition}
\label{sec:segment}
%--------------------------------------------------

% With the object list $\{o_i\}$ established,

\revise{
Given the inferred objects, we use \textit{VLM-based grid localization} to identify object strokes, avoiding the limitations of conventional detectors on sparse sketches. Specifically, the rasterized sketch $\hat{\mathcal{S}}$ is partitioned into a uniform grid $\mathcal G = \{g_{r,c}\}_{r,c=1}^{G}$, where $G$ denotes the grid resolution (default $G = 16$).
% The rasterized sketch $\hat{\mathcal{S}}$ is divided into a uniform $G \times G$ grid (default $G = 16$). 
For each object $o_i$, 
\airevise{$\text{VLM}_{d}$} predicts the grid cells containing that object's strokes. The occupied cell set $\mathcal{C}_i=\{(r,c)\}$ is 
aggregated to derive a bounding box $\mathbf{b}_i = \bigl[y_{\min},\, x_{\min},\, y_{\max},\, x_{\max}\bigr]_i$, which is computed by:
\begin{align}
    y_{\min} &= \frac{\min_{(r,c)\in\mathcal{C}_i} r}{G} \times 1000, \\
    y_{\max} &= \frac{\max_{(r,c)\in\mathcal{C}_i} (r+1)}{G} \times 1000, \\
    x_{\min} &= \frac{\min_{(r,c)\in\mathcal{C}_i} c}{G} \times 1000, \\
    x_{\max} &= \frac{\max_{(r,c)\in\mathcal{C}_i} (c+1)}{G} \times 1000.
    \label{eq:bbox_compute}
\end{align}
}
% \begin{equation}
%     \mathbf{b}_i = \bigl[y_{\min},\, x_{\min},\, y_{\max},\, x_{\max}\bigr]_i,
%     \label{eq:bbox}
% \end{equation}

\revise{
The coordinates are normalized to the range $[0, 1000]$, providing sub-cell resolution while remaining 
representation-agnostic. 
}

\revise{
The bounding box $\mathbf b_i$ initializes a \airevise{box prompt for the Segment Anything Model (SAM)~\cite{kirillov2023segment}}, producing a pixel-accurate mask $\mathbf M_i$ for each object. % AI-CHECK: confirm SAM (and its variant, e.g., ViT-H) is the segmentation model used in the code.
Vector strokes are then assigned to object layers using a geometric criterion: a stroke $s_j$ is assigned to $i$-th layer if its centroid and at least one endpoint lie inside $M_i$. Strokes that satisfy this criterion for no segmented object are classified as background and placed into a shared static layer. This conservative geometric criterion avoids duplicating ambiguous boundary strokes across multiple layers while preserving the integrity of each object representation.
}
% The choice of $G = 16$ reflects a trade-off between localization granularity and the VLM's reliable spatial reasoning capacity; we analyze sensitivity to $G$ in the ablation study (Section~\ref{sec:ablation}).

%--------------------------------------------------
% \subsubsection{Occlusion-aware Sketch Inpainting}
\subsubsection{Occlusion-aware Object Completion}
\label{sec:inpaint}
%--------------------------------------------------
\begin{figure}[t!]
    \centering
    \includegraphics[width=\linewidth]{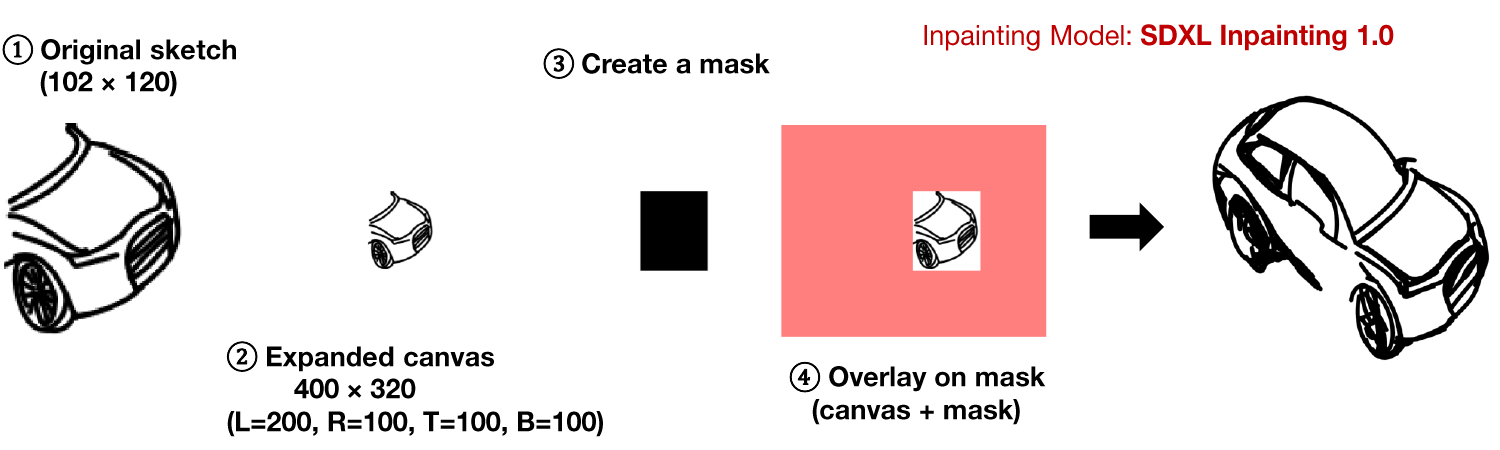}
    \caption{Occlusion-aware object completion. A partially occluded object is completed by constructing an inpainting mask over missing regions, synthesizing plausible geometry with a pre-trained inpainting model, and converting the completed raster output back into vector strokes. 
}
    \label{fig:inpaint}
    \vspace{-3mm}
\end{figure}

\revise{
After layer assignment, background objects often remain structurally incomplete because portions of their geometry are hidden by foreground elements. Animating such incomplete stroke sets often produces discontinuous motion and violates object permanence, resulting in perceptually implausible animations. We therefore reconstruct the missing geometry before motion synthesis.}

% To resolve this, OmniScribble applies an occlusion-aware inpainting step to any background layer $\mathcal{L}_k$ whose spatial extent is partially covered by a foreground mask $\mathbf{M}_j$ ($j \neq k$). The procedure is as follows.

\parag{Occlusion mask construction.}
\revise{
For each background layer ($k$-th layer) whose spatial extent is partially covered by a foreground mask $\mathbf{M}_j$ ($j \neq k$), we rasterize its 
strokes onto a padded canvas and compute the occlusion mask:
\begin{equation}
    \mathbf{O}_k = \mathbf{M}_k^{\text{hull}} 
                   \setminus \mathbf{M}_k^{\text{strokes}},
    \label{eq:occlusion_mask}
\end{equation}
where $\mathbf{M}_k^{\text{hull}}$ is the convex hull of the  visible strokes and $\mathbf{M}_k^{\text{strokes}}$ is the rasterized stroke mask. White pixels in $\mathbf{O}_k$ 
indicate regions to be synthesized, whereas black pixels correspond to preserved sketch content. \airevise{The canvas is padded around the object (Fig.~\ref{fig:inpaint}) so that geometry truncated by the canvas border can also be synthesized.}
% AI-SUGGESTION (use only if it matches the implementation):
% \mathbf{O}_k = \big(\mathbf{M}_k^{\text{hull}} \cup (\mathbf{M}^{\text{pad}}_k \cap \textstyle\bigcup_{j\neq k}\mathbf{M}_j)\big) \setminus \mathbf{M}_k^{\text{strokes}}
}

\parag{Structural completion.}
\revise{
Following the raster-based sketch completion~\cite{NguyenWACV2027}, the masked raster image and $\mathbf{O}_k$ are passed to \airevise{SDXL Inpainting 1.0~\cite{podell2023sdxl,sdxlinpainting}}, which synthesizes structurally coherent content conditioned on the surrounding sketch context. The inpainting model is selected to preserve the sparse and monochromatic characteristics of free-hand sketches while restoring semantically plausible geometry.
}
% We evaluate multiple inpainting backends in the ablation study (Section~\ref{sec:ablation}).

\parag{Vector tracing.}
\revise{
The inpainted regions are subsequently converted back into vector format through \airevise{differentiable rasterization with DiffVG~\cite{li2020differentiable}, in the spirit of optimization-based sketch vectorization~\cite{vinker2022clipasso}}. An initial set of Bézier control points is placed over the synthesized region and iteratively refined to align the rendered curves with the inpainted contours. The recovered paths are then merged into the source SVG as new sublayers beneath the foreground objects, producing a resolution-independent and fully vectorized representation of the completed scene.
}
% After inpainting, every object layer $\mathcal{L}_i$ contains  a structurally complete stroke set. This layer representation  is the input to the motion generation stage described in Section~\ref{sec:motion}.

\subsection{Instruction-Conditioned Motion Generation}
\label{sec:motion}

\subsubsection{Trajectory Prior Initialization}

% Following MoSketch~\cite{liu2025multi}, we employ VLM as a motion planner by parsing the user's textual prompt and utilizing its embedded physical and commonsense priors to deduce logical motion trajectories for every segmented object. The system then translates these proposed trajectories into a series of discrete spatial keyframes% (Fig.~\ref{fig:motion_gen})
% . These keyframes dictate the specific physical motion vectors for each instance, outputting parameters such as normalized translation coordinates, rotation angles, and scaling factors distributed across the requested animation duration.

\revise{
Following MoSketch~\cite{liu2025multi}, we use Gemini 3.5 Flash~\cite{google2026gemini35} as a motion planner to generate $F$ uniformly sampled keyframes for each object $o_i$ from object-centric motion descriptions ${d_k}_{k=1}^{K}$, using the MoSketch keyframe format.
\begin{equation}
    \tau_i = \bigl[(x_f,\, y_f,\, w_f,\, h_f)\bigr]_{f=1}^{F},
\end{equation}
where $(x_f, y_f)$ is the normalized centroid position and $(w_f, h_f)$ is  bounding-box extent of object $o_i$ at frame $f$. 
}
% These four-dimensional keyframes encode the LLM's physical commonsense priors about the translational trajectory and spatial extent of each object over time, leveraging its embedded physical and commonsense knowledge to produce logically consistent motion plans for every segmented object.
\revise{
These keyframes serve two purposes. First, \airevise{as in MoSketch~\cite{liu2025multi},} they define a coarse translational anchor:
\begin{equation}
    \mathbf{Z}^c_i(f) = (x_f - x_1,\; y_f - y_1), 
    \quad f = 1,\ldots,F,
\end{equation}
which preserves the global motion direction prescribed by the \airevise{planner} throughout optimization.
}

% The keyframes are consumed by the motion network in two 
% complementary ways. First, the centroid sequence is converted into a frame-relative displacement signal:
% \begin{equation}
%     \mathbf{Z}^c_i(f) = (x_f - x_1,\; y_f - y_1), 
%     \quad f = 1,\ldots,F,
% \end{equation}
% which is injected as a rigid translation anchor directly into the rendered frames, decoupled from the learned network parameters. This anchoring ensures that the gross motion direction prescribed by the LLM is preserved throughout optimization regardless of the SDS gradient signal. 

\revise{
Second, the complete keyframe sequence is assembled into an object-context tensor $\mathbf{X}_{\text{obj}} \in \mathbb{R}^{N \times F \times 4}$, where $N = \sum_{k=1}^{K} |\mathcal{O}_k|$ is the number of animated objects. This tensor conditions the external branch of the motion network on the inferred spatial dynamics of all participating objects.
}

% Second, the full keyframe sequence $(x_f, y_f, w_f, h_f)$, normalized by canvas height, is arranged to form the object context tensor $\mathbf{X}_{\text{obj}} \in \mathbb{R}^{N \times F \times 4}$, 
% where $N = \sum_{k=1}^{K} |\mathcal{O}_k|$ is the total number of participating objects across all motion groups. 
% $\mathbf{X}_{\text{obj}}$ conditions the external branch of the motion network (Section~\ref{sec:motion}) on the LLM-inferred spatial dynamics of each object.

\revise{
Objects that do not appear in any motion group are regarded as static background elements and are assigned zero displacement throughout optimization.
}

% Strokes belonging to objects absent from any $\tau_i$ — i.e., static background elements identified during relevance filtering in Section~\ref{sec:prompt} — receive zero displacement and are frozen throughout optimization.

\subsubsection{Sketch Motion Modeling}

% \revise{
% Given the object-level trajectory prior, we model the motion of vector strokes through a hierarchical decomposition~\cite{liu2025multi} that separates global object transformations from local non-rigid deformations.
% }

\revise{
Let $\mathbf{p}_j \in \mathbb{R}^{4 \times 2}$ denote\airevise{s} control points of $j$-th cubic Bézier curve. \airevise{We adopt the two-branch motion model of Live-Sketch~\cite{Gal_2024_CVPR}, also used by MoSketch~\cite{liu2025multi}, which decomposes object motion into rigid and non-rigid components.}
}

\revise{
For an object $o_i$, the \textit{external branch} \airevise{(the global path of Live-Sketch)} predicts a sequence of affine transformations parameterized by translation, rotation, scale, and shear, producing an object-level rigid displacement $\Delta\mathbf{Z}^o$. While rigid transformations effectively capture large-scale object motion, they are insufficient for modeling articulated or deformable dynamics\airevise{, which the \textit{internal branch} (the local path of Live-Sketch) handles by predicting non-rigid stroke deformations. Our modification is to parameterize this branch with the Bernstein--Fourier decomposition of Sec.~\ref{sec:smoothing}.} Specifically, fine-grained stroke deformation is modeled by a non-rigid displacement field $\Delta\mathbf{Z}^p$, which accounts for local shape changes.
}
% Specifically, the Bernstein branch produces a smooth low-frequency path, while the Fourier branch captures mid-frequency oscillatory motion. A per-frame residual term further supplements high-frequency, unconstrained point-level displacements. All frequency components are aggregated to form $\Delta\mathbf{Z}^p$. 

\revise{
The final stroke trajectory combines the coarse language prior with two learned deformations:
\begin{equation}
    \Delta\mathbf{Z} = \mathbf{Z}^c + \Delta\mathbf{Z}^o 
    + \Delta\mathbf{Z}^p.
    \label{eq:motion}
\end{equation}
}
\revise{
This decomposition allows the optimization to separately model global object motion and local geometric deformation, substantially improving the controllability of complex multi-object animations.
}

\subsubsection{Motion Smoothing and Stabilized Optimization}
\label{sec:smoothing}

\revise{
Although the motion parameterization in Eq.~\ref{eq:motion} defines a highly flexible motion manifold, directly optimizing the trajectories using compositional \airevise{SDS~\cite{liu2025multi}, built on SDS~\cite{poole2022dreamfusion},} % AI-CHECK: compositional SDS attributed to MoSketch
 often produces temporally unstable artifacts (\textit{e.g.}, inter-frame jitter and gradual geometric drift) due to the stochastic nature of diffusion gradients~\cite{wang2023prolificdreamer,liang2024luciddreamer}. To obtain smooth and structurally faithful animations, we introduce three complementary regularization mechanisms.
}

% While this two-branch decomposition mathematically defines a highly flexible motion manifold, optimizing these stroke trajectories $\Delta\mathbf{Z}$ using compositional Score Distillation Sampling (SDS)~\cite{poole2022dreamfusion} introduces significant visual artifacts. Specifically, standard SDS gradients often exhibit high variance and stochastic noise~\cite{wang2023prolificdreamer,liang2024luciddreamer}, leading to uncontrolled inter-frame jitter and progressive geometric drift in vector animations. To resolve these compounding failure modes and ensure the mathematically defined motion paths translate into fluid, stable animations without destroying the original stroke identity, we introduce a dedicated motion smoothing regularization technique directly into the optimization loop (Section~\ref{sec:smoothing}).

% The motion parameters are optimized using compositional Score Distillation Sampling (SDS)~\cite{...}. However, directly optimizing vector trajectories with SDS often produces severe temporal artifacts, including inter-frame jitter and gradual geometric drift. We therefore introduce three complementary regularization mechanisms.

% Since the diffusion model predicts a denoiser at each independent iteration, the distilled signal lacks global temporal coherence, causing high-frequency fluctuations. To mitigate this, we propose a multi-pronged motion smoothing strategy consisting of \textbf{Reference-based Drift Penalty}, \textbf{Hybrid Trajectory Representation}, and \textbf{Acceleration Regularization}.

\parag{Reference-based Drift Penalty.}

% To mitigate the appearance drift commonly observed in long-term SDS optimization, we incorporate a structural anchoring mechanism inspired by latent-space identity preservation techniques~\cite{poole2022dreamfusion, hertz2022prompt}.

\revise{
To mitigate the appearance drift commonly observed in long-term SDS optimization, we anchor the latent representation of the generated frame to that of the input sketch. The modified optimization signal $\hat{\mathbf{g}}_{\text{total}}$ is defined as:
\begin{color}{black}
\begin{equation}
    \hat{\mathbf{g}}_{\text{total}} = \hat{\mathbf{g}}_{\text{SDS}} + \mu_t \nabla_{z_t}\|\mathbf{z}_t - \mathbf{z}_{\text{ref}} \|_2^2,    
\end{equation}
\end{color}
where $\mathbf{z}_t$ is the latent encoding of the rendered animation frame at optimization step $t$, $\mathbf{z}_{\text{ref}}$ is the latent of the initial static sketch.
The anchoring weight $\mu_t$ follows a linear annealing schedule:
\begin{equation}
    \mu_t = \mu_0 \left(1 - \frac{t}{T}\right),
\end{equation}
where $T$ denotes the total number of optimization iterations. This schedule constrains the optimization during early iterations, when SDS gradients are highly unstable, and gradually relaxes the constraint as the trajectory converges.
}

\parag{Hybrid Trajectory Representation.}

% \revise{
% To balance expressive motion generation and temporal smoothness, we parameterize the non-rigid displacement field $\Delta\mathbf{Z}^p$ using a novel hybrid Bernstein-Fourier representation:
% \begin{equation}
%     \Delta\mathbf{Z}^p = w_{\text{smooth}} \cdot B(\Theta) + (1 - w_{\text{smooth}}) \cdot \left[ F(\Theta) + \delta(\Theta) \right],    
% \end{equation}
% where \(\Theta\) denotes the learnable parameters of the motion network, $B(\cdot)$ is a Bernstein basis capturing smooth low-frequency motion, $F(\cdot)$ is a Fourier basis modeling periodic high-frequency dynamics, and $\delta(\cdot)$ represents a residual correction term. The interpolation weight gradually shifts the optimization from an exploration regime toward a smooth trajectory manifold:
% \begin{equation}
%     w_{\text{smooth}} = 0.5 \cdot \left(1 + \cos\left(\pi \cdot \frac{t - T_{\text{warm}}}{T - T_{\text{warm}}}\right)\right),
% \end{equation}
% where $t$ denotes the current optimization iteration, $T_{\text{warm}}$ is the warm-up cutoff iteration, and $T$ is the total number of iterations. During early optimization, the Fourier and residual branches encourage exploratory motion synthesis. As optimization progresses, the Bernstein component gradually dominates and distills these trajectories into smooth and stable motion patterns.
% }

\begin{color}{black}
Building on Bernstein-based trajectories used in DMT~\cite{farouki2012bernstein,zhu2025vector} and AniClipart~\cite{wu2025aniclipart}, we parameterize non-rigid control-point displacement using a degree-6 Bernstein basis and a low-order Fourier basis
Let $\tau_f=f/(F-1)$ denote the normalized animation time, with $F=20$: 
\begin{equation}
\begin{aligned}
\boldsymbol{\delta}^{p}_{f}
={}&
w_{smooth}(s)\sum_{j=0}^{6}
c_j {6\choose j}\tau_f^j(1-\tau_f)^{6-j}
\\
&+
(1-w_{smooth})\Bigg[
a_0+\sum_{k=1}^{2}
\Big(
a_k^c\cos(2\pi k\tau_f)
\\
&\hspace{2cm}
+a_k^s\sin(2\pi k\tau_f)
\Big)
+0.1\,\mathbf{r}_f
\Bigg].
\end{aligned}
\end{equation}
The Fourier frequencies $k\in\{1,2\}$ and all basis functions are fixed,
while their coefficients and frame-wise residuals are predicted by the
motion-refinement network. After a warm-up stage, we gradually shift the
trajectory from the flexible Fourier--residual representation toward the
smoother Bernstein representation using
\begin{equation}
w_{smooth}(s)=
\frac{1}{2}
\left[
1-\cos\left(
\pi\frac{s-S_{\mathrm{warm}}}
{S-S_{\mathrm{warm}}}
\right)
\right],
\end{equation}
for $s\geq S_{\mathrm{warm}}$. This schedule allows flexible motion exploration early in optimization and progressively suppresses high-frequency variations, yielding smoother and more temporally stable trajectories.
\end{color}

\parag{Acceleration Regularization.}

\revise{
% To further ensure temporal consistency, we incorporate the Temporal ARAP constraint as an explicit physical prior~\cite{rai2024enhancing}. For a sequence of control points $\mathbf{P}_f$ at frame $f$, we minimize the second-order temporal derivative:
Given a sequence of control points $\mathbf{P}_f$ at frame $f$, to further enforce temporal coherence, we penalize abrupt velocity changes by minimizing the second-order temporal derivative of the control points:
\begin{equation}
    \mathcal{L}_{\text{accel}} = \frac{1}{F-2} \sum_{f=2}^{F-1} \left\| \mathbf{P}_{f+1} - 2\mathbf{P}_f + \mathbf{P}_{f-1} \right\|^2,
\end{equation}
where $\mathbf{P}_f = \{\mathbf{p}_j + \Delta\mathbf{Z}_f\}_j$ collects the displaced control points of all strokes at frame $f$, with $\Delta\mathbf{Z}_f$ denoting the total per-stroke displacement at that frame. This regularizer penalizes abrupt velocity changes and encourages trajectories that obey the principle of inertia, producing smoother and more physically plausible animations.
}

% By penalizing abrupt changes in velocity, this term ensures that the predicted motion follows the principle of inertia, resulting in animations that are not only visually aligned with the text but also physically plausible.

\parag{Optimization Objective.}

% The aforementioned components are integrated into an iterative optimization framework that seamlessly transitions from semantic discovery to physical refinement. 

\revise{
At each iteration $t$, the motion network predicts the stroke deformation $\Delta Z^{p}$ and renders the corresponding animation frames. The rendered sequence is evaluated by the T2V diffusion prior to compute the base SDS gradient. This semantic signal is combined with the physical prior through the joint optimization objective:
\begin{equation}
     \mathcal{L}_{\text{total}} = \mathcal{L}_{\text{SDS}} + \lambda_{\text{accel}}(t) \mathcal{L}_{\text{accel}},
\end{equation}
where $\lambda_{\text{accel}}(t)$ is gradually increased during the early optimization stage. The SDS gradient provides the ``force'' for motion, while $\mathcal{L}_{\text{accel}}$ acts as the ``friction'' that prevents erratic velocity changes. The resulting gradients are modulated by the reference-based drift penalty $\hat{\mathbf{g}}_{\text{total}}$ to update motion parameters $\Theta$, yielding semantically aligned, structurally faithful, and temporally smooth animations.
}

% Combined with the reference-based drift penalty $\hat{\mathbf{g}}_{\text{total}}$ and the hybrid trajectory representation $\Delta\mathbf{Z}^p$, this objective enables OmniScribble to synthesize temporally coherent, semantically aligned, and structurally faithful multi-object vector animations.

% \revise{
% The resulting gradients are modulated by the reference-based drift penalty $\hat{\mathbf{g}}_{\text{total}}$ to update motion parameters $\Theta$, yielding semantically aligned, structurally faithful, and temporally smooth animations.
% }

% Before updating the network parameters $\Theta$, the raw gradients are passed through the Reference-based Drift Penalty. This modifies the update signal to maintain strict structural anchoring to $\mathbf{z}_{\text{ref}}$. By synergizing these complementary smoothing mechanisms, OmniScribble is capable of synthesizing complex, multi-object animations that are semantically rich, structurally consistent, and strictly free of temporal jitter.

\section{Experiments}

\subsection{Implementation Details}
\label{sec:implement}

% \revise{OmniScribble operates as a fully automatic LLM/VLM pipeline that requires no human intervention beyond the input sketch $\mathcal{S}$. In the first stage, the \textbf{[VLM name]} processes the rasterized sketch $\hat{\mathcal{S}}$ to generate a global motion prompt $\mathcal{P}$ together with its decomposition ${(d_k,\mathcal{O}*k)}*{k=1}^{K}$, thereby identifying the participating objects and their corresponding motion descriptions. The same model subsequently performs grid-based spatial reasoning over $\hat{\mathcal{S}}$ to localize each object and predict its bounding box $\mathbf{b}_i$, which serves as the initialization for the segmentation module. In the second stage, the \textbf{[LLM name]} consumes the decomposed motion descriptions ${d_k}$ and predicts per-object keyframe trajectories ${\tau_i}$, providing a coarse motion prior for the subsequent diffusion-guided optimization. All prompt templates and model details are provided in the Appendix.
% }

\revise{
\airevise{OmniScribble operates as a fully automatic pipeline. Given an input sketch $\mathcal{S}$, the models are assigned as follows: (i) Gemini 3.5 Flash~\cite{google2026gemini35} ($\text{VLM}_{p}$) generates the global motion prompt $\mathcal{P}$ from $\hat{\mathcal{S}}$; (ii) Gemma-4-12B~\cite{google2026gemma4} ($\text{VLM}_{d}$) decomposes $\mathcal{P}$ into $\{(d_k,\mathcal{O}_k)\}_{k=1}^{K}$ and predicts the grid-based boxes $\{\mathbf{b}_i\}$; (iii) SAM~\cite{kirillov2023segment} converts boxes into masks; (iv) SDXL Inpainting 1.0~\cite{podell2023sdxl,sdxlinpainting} and DiffVG~\cite{li2020differentiable} complete and re-vectorize occluded objects; (v) Gemini 3.5 Flash, used as the motion planner, predicts the keyframe trajectories $\{\tau_i\}$ from $\{d_k\}$; and (vi) ModelScope T2V~\cite{wang2023modelscope} provides the SDS prior.} \textcolor{black}{The reconstructed vector objects are optimized under SDS guidance from a frozen pretrained video diffusion model~\cite{wang2023modelscope}. Unless otherwise specified, each animation contains $20$ frames and is optimized for $500$ iterations. The complete pipeline takes about 80 minutes per animation on a single NVIDIA A100 SXM4 GPU, with approximately 26 GB peak GPU memory usage.}
}

\subsection{Experimental Settings}
\paragraph{Dataset.}

% Existing sketch datasets have progressively evolved from single-object to scene-level representations. Early collections such as QuickDraw~\cite{jongejan2016quickdraw}  predominantly focus on isolated, single-object sketches. Later datasets like FS-COCO~\cite{chowdhury2022fs} and InkScenes~\cite{tang2025inklayer} advanced the field by providing complex multi-object spatial arrangements and scene-level contexts. Furthermore, recent works like MoSketch~\cite{liu2025multi} introduced datasets specifically designed for multi-object sketch animation. However, these existing datasets often lack dense compositions where objects heavily occlude one another. To handle this specific struggle, we curated a custom evaluation dataset comprising 30 multi-object scene sketches (Fig.~\ref{fig:curated_dataset}). This collection is specifically designed to challenge the system with occluded objects and overlapping strokes, reflecting the complex and intertwined nature of authentic free-hand human drawings.

\begin{figure}[t!]
    \centering
    \setlength{\tabcolsep}{1pt} 
    \renewcommand{\arraystretch}{0.5} 
    
    \begin{tabular}{ccccc}
        \includegraphics[width=0.19\linewidth]{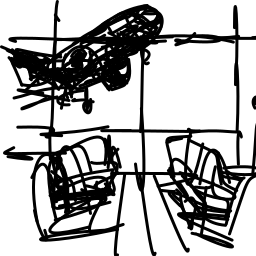} &
        \includegraphics[width=0.19\linewidth]{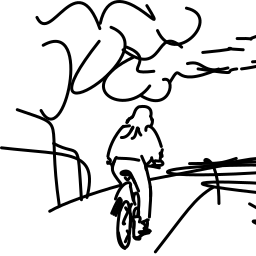} &
        \includegraphics[width=0.19\linewidth]{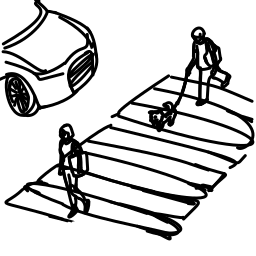} &
        \includegraphics[width=0.19\linewidth]{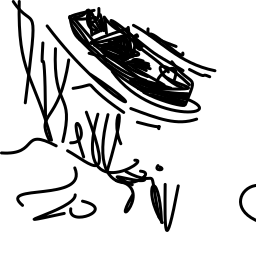} &
        \includegraphics[width=0.19\linewidth]{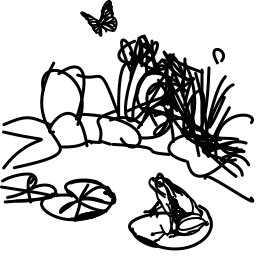} \\
        
        \includegraphics[width=0.19\linewidth]{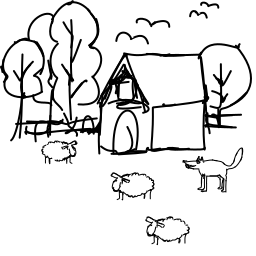} &
        \includegraphics[width=0.19\linewidth]{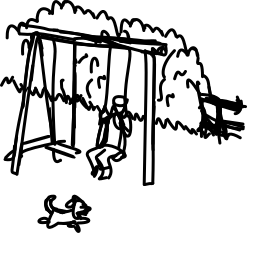} &
        \includegraphics[width=0.19\linewidth]{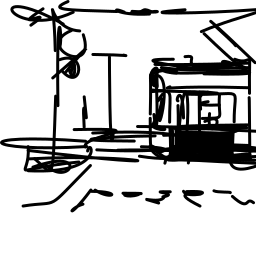} &
        \includegraphics[width=0.19\linewidth]{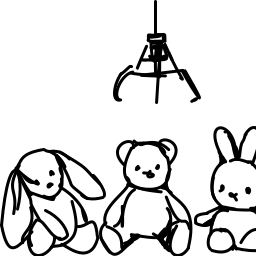} &
        \includegraphics[width=0.19\linewidth]{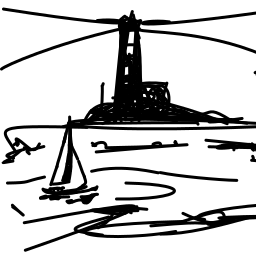} \\
        
        \includegraphics[width=0.19\linewidth]{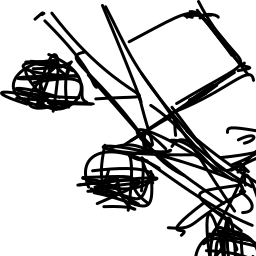} &
        \includegraphics[width=0.19\linewidth]{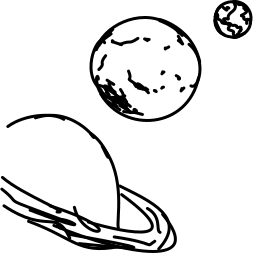} &
        \includegraphics[width=0.19\linewidth]{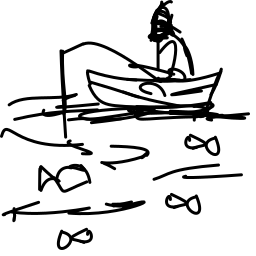} &
        \includegraphics[width=0.19\linewidth]{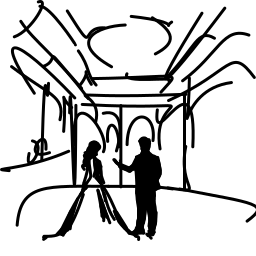} &
        \includegraphics[width=0.19\linewidth]{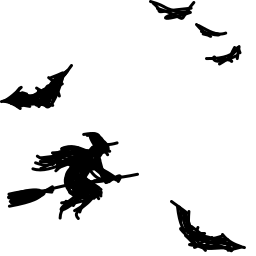}
    \end{tabular}
    
    \vspace{-2mm}
    \caption{\airevise{Examples from} our curated dataset consisting of \textcolor{black}{60} \airevise{new} multi-object scene sketches, designed to evaluate complex spatial interactions and occlusion handling.}
    \label{fig:curated_dataset}
    \vspace{-5mm}
\end{figure}

\begin{color}{black}
    Existing sketch datasets~\cite{jongejan2016quickdraw, chowdhury2022fs, tang2025inklayer, liu2025multi} provide multi-object sketches but rarely feature densely interacting scenes with substantial stroke entanglement and occlusion. We therefore evaluate on 120 multi-object vector sketches, comprising 60 from the MoSketch benchmark~\cite{liu2025multi} and 60 additional sketches curated to cover diverse interactions, heavy stroke entanglement, and occlusion patterns (Fig.~\ref{fig:curated_dataset}).
\end{color}

\vspace{-5mm}
\parag{Evaluation Metrics. }

\revise{
\airevise{Following Live-Sketch~\cite{Gal_2024_CVPR}, we adopt \textit{Text-to-video (T2V) Alignment}, which measures the alignment between generated videos and textual intent using X-CLIP~\cite{ma2022x}, and \textit{Sketch-to-video (S2V) Consistency}, which measures the preservation of sketch structure during animation using CLIP~\cite{radford2021learning}. We also report \textit{Motion Smoothness} and \textit{Dynamic Degree} from VBench~\cite{huang2024vbench,huang2025vbench++} to assess temporal coherence and motion magnitude, respectively.} 
}

\subsection{Comparisons with State-of-the-Arts}

\paragraph{Compared Methods.}

\revise{
We evaluate OmniScribble against both state-of-the-art image-to-video methods, including CogVideoX~\cite{yang2025cogvideox}, Dynamicrafter~\cite{xing2023dynamicrafter}, FlipSketch~\cite{bandyopadhyay2025flipsketch}, and sketch animation methods, including Live-Sketch~\cite{Gal_2024_CVPR}, GroupSketch~\cite{liang2025multi}, and MoSketch~\cite{liu2025multi}. 
}

\revise{
For fair comparison, we standardized inputs across baselines by providing all methods with our automatically generated motion prompts. GroupSketch~\cite{liang2025multi} additionally received our object groups and initial trajectories, eliminating manual intervention.
}

% Keep the three quantitative tables together on the same page.  Placing
% this two-column float before the qualitative figure lets LaTeX put the
% complete results block at the top of the following page.
\begin{table*}[t!]
\centering
\caption{Quantitative comparison with existing sketch-animation methods. The best and second best results are shown in \textbf{\textcolor{red}{bold}} and \textit{\textcolor{blue}{italic}}.}
\vspace{-2mm}
\label{tab:comparison_sota}
\resizebox{\textwidth}{!}{%
\begin{tabular}{l|c|ccc|cccc}
\toprule
\multirow{3}{*}{\textbf{Method}} &
\multirow{3}{*}{\textbf{\begin{tabular}[c]{@{}c@{}}Venue-\\Year\end{tabular}}} & \multicolumn{3}{c|}{\textbf{Our Benchmark}}
& \multicolumn{4}{c}{\textbf{MoSketch Benchmark}} \\
& & \textbf{\begin{tabular}[c]{@{}c@{}}T2V\\Alignment $\uparrow$\end{tabular}} &
\textbf{\begin{tabular}[c]{@{}c@{}}S2V\\Consistency $\uparrow$\end{tabular}} &
\textbf{\begin{tabular}[c]{@{}c@{}}Motion\\Smoothing $\uparrow$\end{tabular}} &
\textbf{\begin{tabular}[c]{@{}c@{}}T2V\\Alignment $\uparrow$\end{tabular}} &
\textbf{\begin{tabular}[c]{@{}c@{}}S2V\\Consistency $\uparrow$\end{tabular}} &
\textbf{\begin{tabular}[c]{@{}c@{}}Motion\\Smoothing $\uparrow$\end{tabular}} &
\textbf{\begin{tabular}[c]{@{}c@{}}Dynamic\\Degree $\uparrow$\end{tabular}} \\
\midrule
Dynamicrafter~\cite{xing2023dynamicrafter} & ECCV'24
& \textcolor{black}{0.177} & \textcolor{black}{0.818} & \textcolor{black}{0.857}
& 0.184 & 0.771 & 0.868 & - \\
CogVideoX~\cite{yang2025cogvideox} & ICLR'25
& \textcolor{black}{0.140} & \textcolor{black}{0.630} & \textcolor{black}{0.873} & 0.141 & 0.610 & 0.747 & - \\
FlipSketch~\cite{bandyopadhyay2025flipsketch} & CVPR'25
& \textcolor{black}{0.190} & \textcolor{black}{0.785} & \textcolor{black}{0.907}
& 0.199 & 0.704 & 0.839 & - \\
Live-Sketch~\cite{Gal_2024_CVPR} & CVPR'24
& \textcolor{black}{0.196} & \textcolor{blue}{\textit{0.946}} & \textcolor{black}{0.927}
& 0.207 & 0.897 & 0.956 & - \\
GroupSketch~\cite{liang2025multi} & MM'25
& \textcolor{black}{0.193} & \textcolor{black}{0.922} & \textcolor{black}{0.934}
& - & - & - & - \\
MoSketch~\cite{liu2025multi} & ICCV'25
& \textcolor{blue}{\textit{0.198}} & \textcolor{black}{0.937} & \textcolor{blue}{\textit{0.958}}
& \textcolor{red}{\textbf{0.218}} & \textcolor{blue}{\textit{0.914}} & \textcolor{blue}{\textit{0.977}} & \textcolor{blue}{\textit{0.283}} \\
\midrule
\textbf{OmniScribble (Ours)} & -
& \textcolor{red}{\textbf{0.202}} & \textcolor{red}{\textbf{0.949}} & \textcolor{red}{\textbf{0.976}}
& \textcolor{blue}{\textit{0.209}} & \textcolor{red}{\textbf{0.942}} & \textcolor{red}{\textbf{0.985}} & \textcolor{red}{\textbf{0.331}} \\
\bottomrule
\end{tabular}%
}

\vspace{-4mm}
\end{table*}

\begin{table}[t!]
\centering
\caption{Quantitative ablation study of proposed components in motion optimization\airevise{ on our 60-sketch benchmark (same setting as Table~\ref{tab:comparison_sota}, left)}.}
\vspace{-2mm}
\label{tab:ablation}
\resizebox{\columnwidth}{!}{%
% \begin{tabular}{lcccc}
\begin{tabular}{lccc}
\toprule
\textbf{Configuration} & \textbf{\begin{tabular}[c]{@{}c@{}}T2V\\ Alignment $\uparrow$\end{tabular}} & \textbf{\begin{tabular}[c]{@{}c@{}}S2V\\ Consistency $\uparrow$\end{tabular}} & \textbf{\begin{tabular}[c]{@{}c@{}}Motion\\ Smoothing $\uparrow$\end{tabular}} \\ %& \textbf{\begin{tabular}[c]{@{}c@{}}Dynamic\\ Degree $\uparrow$\end{tabular}} \\ 
\midrule
w/o Reference Drift Penalty & \textcolor{black}{0.196} & \textcolor{black}{0.939} & \textcolor{black}{0.952} \\
w/o Hybrid Trajectory & \textcolor{black}{0.182} & \textcolor{black}{0.945} & \textcolor{black}{0.959} \\
w/o Acceleration Reg. & \textcolor{black}{0.189} & \textcolor{black}{0.943} & \textcolor{black}{0.961} \\
% AI-TEMPLATE (requested by b7zG and N8mk; uncomment after running):
% \airevise{w/o Object Completion$^\dagger$} & \airevise{0.xxx} & \airevise{0.xxx} & \airevise{0.xxx} \\
% \airevise{MoSketch + Completion$^\dagger$} & ... \\
% \airevise{MoSketch + Motion stack} & ... \\
% ($^\dagger$ evaluated on the subset of scenes in which an occluded object moves or is uncovered; also add a Dynamic Degree column and mean$\pm$std over seeds)
\midrule
\textbf{OmniScribble (Full)} & \textcolor{black}{\textbf{0.202}} & \textcolor{black}{\textbf{0.949}} & \textcolor{black}{\textbf{0.976}} \\
\bottomrule
\end{tabular}%
}
\vspace{-5mm}
\end{table}

\parag{Qualitative Results.}

\begin{figure}[t!]
    \centering
    % \includegraphics[width=\linewidth]{figures/qualitative_comparison.pdf}
    % \vspace{-8mm}
    % \caption{Comparison with vector sketch animation methods. OmniScribble produces smoother and more coherent multi-object animations.}
    % \label{fig:comparison_1}
    % \vspace{3mm}
    \includegraphics[width=\linewidth]{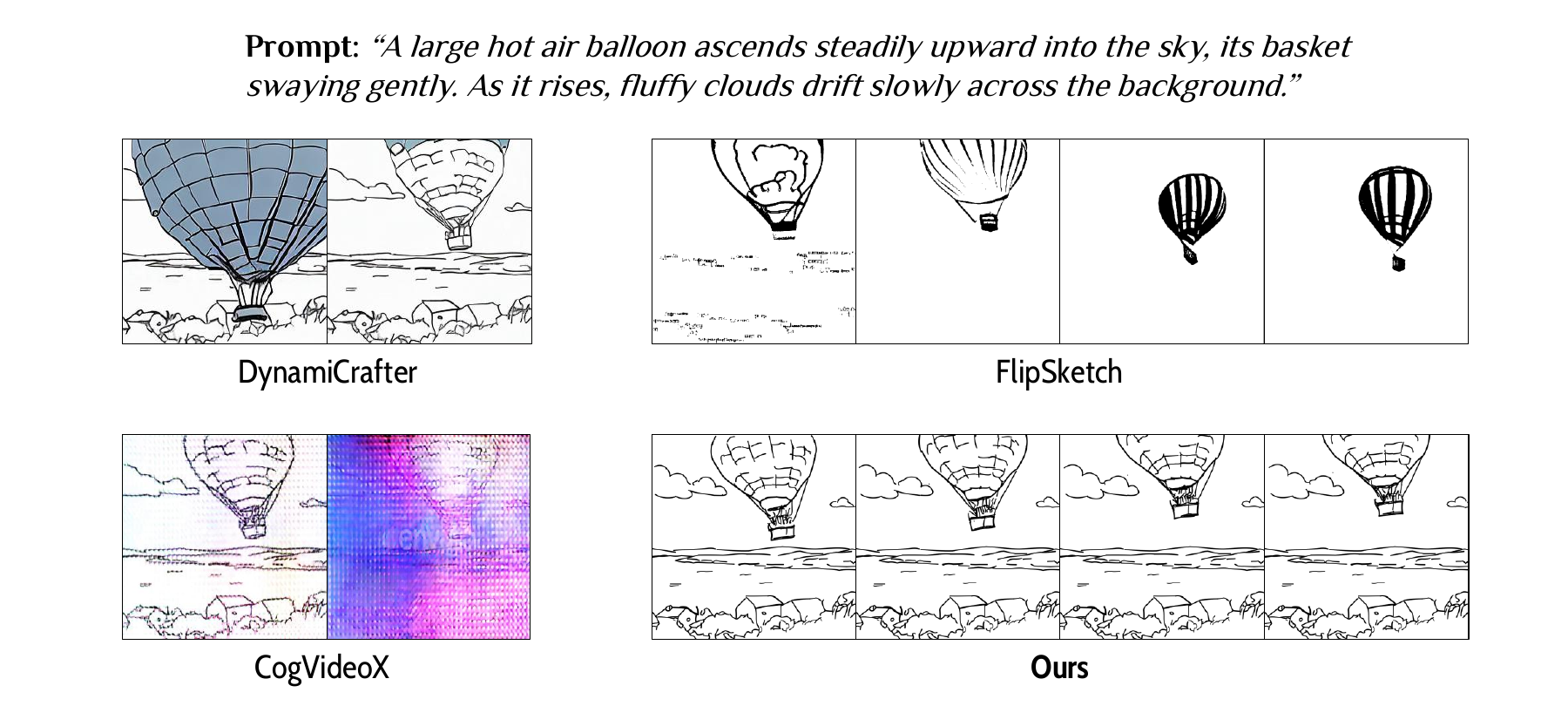}
    \vspace{-5mm}
    \caption{Comparison with image-to-video methods. OmniScribble preserves sketch structure and vector appearance while generating plausible motions.}
    \label{fig:comparison_2}
    \vspace{-6mm}
\end{figure}

\revise{
Figures~\ref{fig:teaser}, \ref{fig:comparison_2} show that OmniScribble produces smoother, more coherent multi-object animations while preserving sketch structure and object identities. Unlike prior methods, which suffer from motion jitter, object interference, or visual distortions, OmniScribble maintains semantically consistent interactions.
}

\parag{Quantitative Results.}

\revise{
As shown in Table~\ref{tab:comparison_sota}, OmniScribble achieves the best overall balance between semantic alignment, structural fidelity, and temporal stability. However, the small T2V and S2V margins and the tendency of S2V to favor limited motion motivate relying primarily on the user study (Sec.~\ref{sec:user_study}) to establish improvements.
}

% Table~\ref{tab:comparison_sota} shows the quantitative comparisons between OmniScribble and baseline methods. OmniScribble achieves the best performance in both Text-to-Video Alignment and Motion Smoothness, demonstrating its ability to generate animations that better follow textual descriptions while maintaining temporally smooth motion. 

% Although SDS-based methods like Live-Sketch exhibit slightly higher ``S2V Consistency", generative video generation baselines generally suffer from an inability to preserve visual appearance and structural layout of the input sketches. In contrast, OmniScribble maintains a robust balance across all metrics.

\subsection{Ablation Study}

% \begin{figure}[t!]
%     \centering
%     \includegraphics[width=\linewidth]{figures/ablation.pdf}
%     \caption{\textbf{Qualitative comparisons for multi-object sketch animation.}}
%     \label{fig:ablation}
% \end{figure}

\iffalse
\begin{table}[t!]
\centering
\caption{Quantitative ablation study of proposed components in motion optimization\airevise{ on our 60-sketch benchmark (same setting as Table~\ref{tab:comparison_sota}, left)}.}
\vspace{-2mm}
\label{tab:ablation}
\resizebox{\columnwidth}{!}{%
% \begin{tabular}{lcccc}
\begin{tabular}{lccc}
\toprule
\textbf{Configuration} & \textbf{\begin{tabular}[c]{@{}c@{}}T2V\\ Alignment $\uparrow$\end{tabular}} & \textbf{\begin{tabular}[c]{@{}c@{}}S2V\\ Consistency $\uparrow$\end{tabular}} & \textbf{\begin{tabular}[c]{@{}c@{}}Motion\\ Smoothing $\uparrow$\end{tabular}} \\ %& \textbf{\begin{tabular}[c]{@{}c@{}}Dynamic\\ Degree $\uparrow$\end{tabular}} \\ 
\midrule
w/o Reference Drift Penalty    & \textcolor{black}{0.196} & \textcolor{black}{0.939} & \textcolor{black}{0.952} \\ % & \textbf{0.615} \\
w/o Hybrid Trajectory          & \textcolor{black}{0.182} & \textcolor{black}{0.945} & \textcolor{black}{0.959} \\ %& 0.555 \\
w/o Acceleration Reg.   & \textcolor{black}{0.189} & \textcolor{black}{0.943} & \textcolor{black}{0.961} \\ %& \textbf{0.615} \\ 
\midrule
\textbf{OmniScribble (Full)}   & \textcolor{black}{\textbf{0.202}} & \textcolor{black}{\textbf{0.949}} & \textcolor{black}{\textbf{0.976}} \\ %& 0.357 \\ 
\bottomrule
\end{tabular}%
}
% \vspace{-3mm}
\end{table}
\fi

% \parag{Motion Optimization.}

\revise{

Table~\ref{tab:ablation} demonstrates that proposed components in motion
optimization contribute meaningfully to the final performance. The
reference-based drift penalty preserves sketch appearance by preventing
long-term SDS drift, the hybrid Bernstein--Fourier representation
supports smooth and expressive motion, and acceleration regularization improves
temporal coherence. Removing any component degrades the overall balance. Stage~1 further show improved grid-based localization and qualitative occlusion completion, although comprehensive component-level quantitative evaluation remains lacking.
}

\begin{table}[t]
\centering
\caption{Pairwise user preference results from the user study (\%). OmniScribble is consistently preferred over all baselines across all evaluation criteria.}
\vspace{-2mm}
\label{tab:user_preference}
\resizebox{\linewidth}{!}{
\begin{tabular}{lcccc}
\toprule
\makecell{\textbf{OmniScribble}\\ \textbf{vs. Method}} & \makecell{\textbf{Motion}\\ \textbf{Naturalness}} & \makecell{\textbf{Temporal}\\ \textbf{Smoothness}} & \makecell{\textbf{Caption}\\ \textbf{Alignment}} & \makecell{\textbf{Sketch Shape}\\ \textbf{Fidelity}} \\
\midrule
FlipSketch~\cite{bandyopadhyay2025flipsketch}  & 75.0 & 80.6 & 81.9 & 80.6 \\
Live-Sketch~\cite{Gal_2024_CVPR} & 88.8 & 86.3 & 88.8 & 83.1 \\
GroupSketch~\cite{liang2025multi} & 86.3 & 88.8 & 84.4 & 75.0 \\
MoSketch~\cite{liu2025multi}     & 77.5 & 82.2 & 76.9 & 67.8 \\
\bottomrule
\end{tabular}
}
\vspace{-5mm}
\end{table}

\subsection{User Study}
\label{sec:user_study}

\iffalse
\begin{table}[t!]
\centering
\caption{Pairwise user preference results from the user study (\%). OmniScribble is consistently preferred over all baselines across all evaluation criteria. Higher is better.}
\vspace{-2mm}
\label{tab:user_preference}
\resizebox{\linewidth}{!}{
\begin{tabular}{lcccc}
\toprule
\makecell{\textbf{OmniScribble}\\ \textbf{vs. Method}} & \makecell{\textbf{Motion}\\ \textbf{Naturalness}} & \makecell{\textbf{Temporal}\\ \textbf{Smoothness}} & \makecell{\textbf{Caption}\\ \textbf{Alignment}} & \makecell{\textbf{Sketch Shape}\\ \textbf{Fidelity}} \\
\midrule
FlipSketch~\cite{bandyopadhyay2025flipsketch}  & 75.0 & 80.6 & 81.9 & 80.6 \\
Live-Sketch~\cite{Gal_2024_CVPR} & 88.9 & 86.1 & 88.9 & 83.3 \\
GroupSketch~\cite{liang2025multi} & 86.1 & 88.9 & 84.7 & 75.0 \\
MoSketch~\cite{liu2025multi}     & 77.5 & 82.1 & 76.8 & 67.9 \\
\bottomrule
\end{tabular}
}
\vspace{-7mm}
\end{table}
\fi

\revise{We conducted a pairwise preference study with 40 participants, comparing OmniScribble against FlipSketch~\cite{bandyopadhyay2025flipsketch}, Live-Sketch~\cite{Gal_2024_CVPR}, GroupSketch~\cite{liang2025multi}, and MoSketch~\cite{liu2025multi} under four criteria: Motion Naturalness, Temporal Smoothness, Caption Alignment, and Sketch Shape Fidelity (Table~\ref{tab:user_preference}). Participants consistently preferred OmniScribble across all criteria, with particularly strong gains in Motion Naturalness and Caption Alignment, while improvements in Temporal Smoothness and Sketch Shape Fidelity further support its motion stability and structural preservation. \textcolor{black}{All baseline--criterion comparisons remain significant under two-way cluster-robust logistic analysis with Holm correction ($p_{\mathrm{Holm}}<0.001$); full protocol details and 95\% confidence intervals are provided in the supplementary material.}}

\section{Conclusion}

% \revise{
% We presented OmniScribble, an automatic framework for multi-object vector sketch animation that unifies scene understanding and motion generation through instruction-conditioned reasoning. By integrating layer-wise object reconstruction, occlusion-aware completion, and diffusion-guided motion synthesis with stabilized trajectory optimization, our method generates coordinated and temporally coherent animations directly from complex scene sketches without manual decomposition or per-object prompting. Experiments and user studies demonstrate that OmniScribble consistently outperforms existing methods in animation quality, temporal coherence, and authoring efficiency. Future work will investigate stronger multimodal reasoning and physics-aware multi-agent planning to better handle densely populated scenes with complex object interactions.
% }

\textcolor{black}{We presented {OmniScribble}, an automatic multi-object vector sketch animation framework that reconstructs occluded geometry and stabilizes diffusion-guided motion without manual intervention. Building on Live-Sketch and MoSketch, OmniScribble improves structural fidelity and temporal coherence, as demonstrated by experiments and user studies. Limitations include modest gains in automatic metrics and missing evaluations of stroke assignment and reconstruction fidelity. Future work will explore multimodal and physics-aware motion reasoning alongside more comprehensive component-level evaluation.}
\vspace{-2mm}
\section*{Acknowledgments}
This research is funded by Vietnam National University - Ho Chi Minh City (VNU-HCM) under Grant Number B2026-18-17.
\maketitlesupplementary

% \appendix

\section{Background on Score Distillation Sampling}
\label{app:sds}

Score Distillation Sampling (SDS)~\cite{poole2022dreamfusion} is an optimization technique that distills the generative prior of a pretrained diffusion model into a differentiable parameter space. Given a differentiable renderer $g(\Theta)$ that produces an image or video $\mathbf{x} = g(\Theta)$ from parameters $\Theta$, SDS optimizes $\Theta$ such that the rendered output looks like a 
plausible sample from the diffusion model conditioned on a text prompt $y$. Concretely, SDS encodes the rendered output into the diffusion model's latent space as $\mathbf{z} = \mathcal{E}(\mathbf{x})$, adds noise at a randomly sampled timestep $t$ to obtain $\mathbf{z}_t$, and computes the gradient:
\begin{equation}
    \nabla_\Theta \mathcal{L}_{\text{SDS}} = 
    \mathbb{E}_{t, \boldsymbol{\epsilon}} \left[
    w(t) \left( \hat{\boldsymbol{\epsilon}}_\phi(\mathbf{z}_t; y, t) 
    - \boldsymbol{\epsilon} \right) 
    \frac{\partial \mathbf{z}}{\partial \Theta}
    \right],
\end{equation}
where $\hat{\boldsymbol{\epsilon}}_\phi$ is the noise predicted by the diffusion model, $\boldsymbol{\epsilon}$ is the ground-truth noise, and $w(t)$ is a timestep-dependent weighting function. Intuitively, the SDS gradient steers $\Theta$ toward regions of the parameter space whose renderings are deemed plausible by the diffusion prior, without requiring any paired training data.

\paragraph{Why SDS Produces Temporal Artifacts in Animation.}
When applied to video or multi-frame animation, SDS inherently struggles with temporal consistency. At every optimization iteration, SDS samples a random diffusion timestep $t$ and Gaussian noise $\boldsymbol{\epsilon}$ to estimate the score function. Consequently, the optimization gradient is highly stochastic and only reflects the static plausibility of the current rendered sample under the diffusion prior, without explicitly enforcing temporal relationships across consecutive animation frames. As a result, consecutive optimization updates fluctuate due to these stochastic score estimates, often introducing high-frequency oscillations (jitter) into the optimized motion trajectories. 

Furthermore, unconstrained SDS optimization often leads to geometric drift, whereby the rendered content progressively deviates from the input identity over long optimization horizons. This occurs because SDS solely optimizes the diffusion objective without explicitly preserving the original geometry, gradually moving the solution toward alternative plausible modes preferred by the generative prior.

In the context of vector sketch animation, these failure modes are particularly damaging. Unlike raster images, vector strokes possess explicit control point positions that are directly displaced by the gradient signal. Unconstrained SDS updates therefore manifest as erratic control point movements, causing strokes to lose their original geometric structure and producing animations that are visually inconsistent with the input sketch.

% \paragraph{How OmniScribble Addresses SDS Limitations.}
% To mitigate these limitations, OmniScribble introduces three synergistic regularization mechanisms that regularize the optimization landscape. The Hybrid Trajectory Representation reduces sensitivity to noisy SDS updates by constraining motion optimization to a structured trajectory manifold, rather than allowing arbitrary per-frame displacements. To handle the remaining gradient noise, the Acceleration Regularization penalizes abrupt velocity changes, thereby reducing the optimizer's tendency to overfit stochastic gradient fluctuations. Finally, the Drift Penalty explicitly anchors the stroke geometry to the original input sketch over time. Together, these mechanisms substantially stabilize the SDS optimization process, resulting in smoother, more temporally coherent, and structurally faithful sketch animations.

\section{User Study Evaluation Criteria}
\label{app:user_study}

\subsection{Evaluation Criteria}
Participants in the user study were asked to evaluate each animation pair according to four perceptual criteria, defined as follows.

\paragraph{Motion Naturalness.}
Motion Naturalness measures the degree to which the animated movements of each object appear physically plausible and semantically coherent with the depicted scene. Participants were asked to judge whether the type, direction, and speed of each object's motion conform to real-world expectations. 

\paragraph{Temporal Smoothness.}
Temporal Smoothness assesses the frame-to-frame consistency of the animation. Participants were asked to identify whether the motion of each object progresses continuously and without abrupt discontinuities, jitter, or sudden positional jumps between consecutive frames.

\paragraph{Caption Alignment.}
Caption Alignment evaluates the semantic correspondence between the animation and the automatically generated motion caption $\mathcal{P}$ displayed alongside the video. Participants were asked to judge whether the motions depicted in the animation faithfully reflect the scene dynamics described in $\mathcal{P}$, including the identity of the moving objects, the type of motion, and any described interactions between objects. 

\paragraph{Sketch Shape Fidelity.}
Sketch Shape Fidelity measures the degree to which the animated strokes preserve the geometric identity of the sketch throughout the animation. Participants were asked to assess whether the shape, proportions, and stroke structure of each object remain recognizable and undistorted across all frames, irrespective of the motion applied. 
\begin{color}{black}
\subsection{Study Protocol}

We recruited 40 participants from different universities. Participants were
not informed of the research hypothesis or the identity of any compared
method. Each comparison consisted of two animations displayed only as
\textit{A} and \textit{B}. Their left/right placement was independently
randomized for every comparison, and method identities were completely hidden.

All animations were displayed as animated GIFs under identical viewing settings. Each participant evaluated 20 scene--method
comparisons corresponding to 20 distinct scene sketches drawn from a pool of
60 sketches: four against FlipSketch, four against GroupSketch, four against
Live-Sketch, and eight against MoSketch.

For each comparison, participants made a separate A/B choice according to
each of four perceptual criteria: Motion Naturalness, Temporal Smoothness,
Caption Alignment, and Sketch Shape Fidelity.

\subsection{Statistical Analysis}

For each baseline and evaluation criterion, each A/B judgment is encoded as a
binary variable indicating whether OmniScribble is preferred. We fit an
intercept-only logistic regression,
\begin{equation}
\begin{aligned}
p &:= P(\text{OmniScribble preferred}), \\
\operatorname{logit}(p)
  &= \log\frac{p}{1-p}
   = \beta_0 .
\end{aligned}
\end{equation}
and test the null hypothesis $\beta_0=0$, corresponding to chance-level
preference $P(\text{OmniScribble preferred})=0.5$.

Because each participant evaluates multiple scenes and each scene receives
multiple judgments, individual observations are not fully independent.
We therefore estimate two-way cluster-robust covariance, clustering
simultaneously by participant and scene. The test statistic is evaluated
using conservative degrees of freedom determined by the smaller number of
participant and scene clusters minus one.

The 95\% confidence intervals are constructed in logit space using the
cluster-robust standard errors and subsequently transformed back to preference
probabilities. Since four baselines are evaluated under four perceptual
criteria, yielding 16 hypothesis tests, we apply Holm's correction for
multiple comparisons. All 16 comparisons remain statistically significant
after correction ($p_{\mathrm{Holm}}<0.001$).
% AI-CHECK: intervals back-transformed from logit space are asymmetric around the point estimate; the reported intervals (e.g., 75.0 [66.4, 83.6], 88.9 [81.4, 96.4]) are symmetric. Please re-run the analysis script and update the intervals and Fig. 1.

Fig.~\ref{fig:user_study_statistics} reports the OmniScribble preference
rates and their 95\% confidence intervals. The preference results are
consistently above chance across all baseline--criterion combinations.
For example, OmniScribble achieved a \textbf{75.0\%} preference over
FlipSketch for Motion Naturalness (95\% CI: [67.8, 81.1]) and a
\textbf{67.8\%} preference over MoSketch for Sketch Shape Fidelity
(95\% CI: [62.5, 72.7]). The strongest preferences are observed for
Motion Naturalness against Live-Sketch (\textbf{88.8\%}, 95\% CI:
[82.9, 92.8]) and Temporal Smoothness against GroupSketch
(\textbf{88.8\%}, 95\% CI: [82.9, 92.8]). All confidence intervals lie
entirely above the 50\% chance level, providing consistent evidence of
preference for OmniScribble across all baselines and perceptual criteria.

\begin{figure}[t!]
    \centering
    \includegraphics[width=\linewidth]{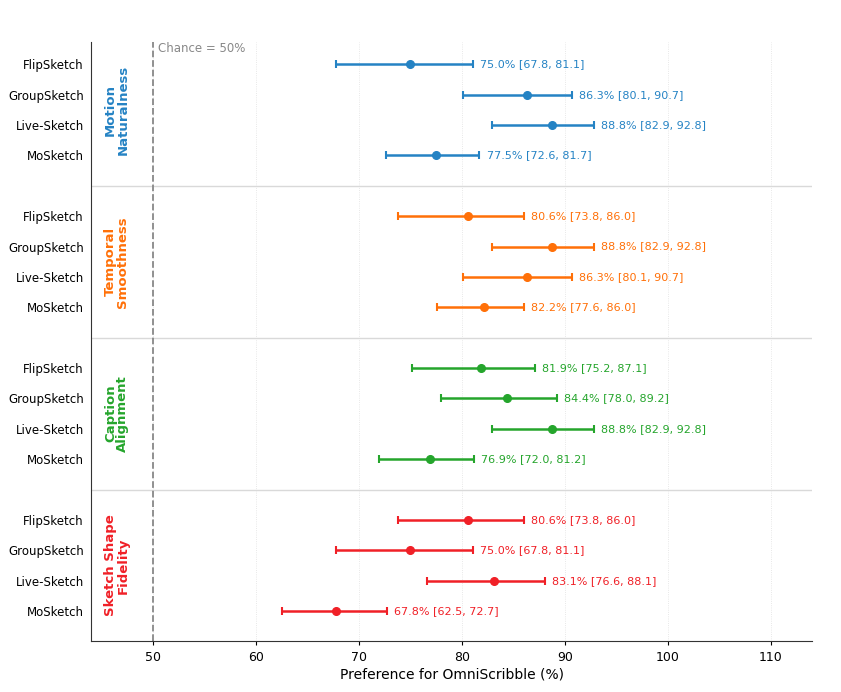}
    \vspace{-5mm}
    \caption{
    Statistical analysis of the pairwise user study. Points denote OmniScribble preference rates, and horizontal error bars denote 95\% confidence intervals estimated using two-way cluster-robust logistic regression. Colors denote the four perceptual evaluation criteria. The dashed vertical line indicates chance-level preference (50\%). All 16 baseline--criterion comparisons remain statistically significant after Holm correction ($p_{\mathrm{Holm}}<0.001$).
    }
    \vspace{-5mm}
    \label{fig:user_study_statistics}
\end{figure}
\end{color}

\section{Implementation Details}
\label{app:instruct}

\paragraph{Model assignment.} Gemini 3.5 Flash~\cite{google2026gemini35} produces the global motion prompt $\mathcal{P}$ (Sec.~\ref{app:prompt_gen}) and the keyframe trajectories $\tau_i$. Gemma-4-12B~\cite{google2026gemma4} produces the decomposition $\{(d_k,\mathcal{O}_k)\}$ and the grid-based boxes (Sec.~\ref{app:grid}). Boxes are converted into masks by SAM~\cite{kirillov2023segment}, occluded regions are completed by SDXL Inpainting 1.0~\cite{podell2023sdxl,sdxlinpainting}, and completed regions are re-vectorized with DiffVG~\cite{li2020differentiable}. The SDS prior is ModelScope T2V~\cite{wang2023modelscope}. Other models appear only in the planner comparison of Sec.~\ref{app:ablation}.

\subsection{Instructions for Prompt Generation}
\label{app:prompt_gen}

\begin{tcolorbox}[colback=white, 
                  colframe=black!70!white,
                  boxrule=0.8pt,
                  sharp corners,
                  width=\columnwidth,
                  left=3mm, 
                  right=3mm,
                  top=3mm,
                  bottom=3mm,
                  breakable,
                  enhanced,
                  drop fuzzy shadow,
                  fontupper=\footnotesize]

\noindent \textbf{You are a motion-aware scene analysis assistant specialized in animating vector sketch images.} 

\vspace{1mm}

Given a rasterized sketch, your task is to (i) identify all visually distinguishable objects present in the scene, (ii) infer physically plausible motions for each object based on its semantic category and spatial context, (iii) compose a single globally coherent motion prompt describing the overall scene dynamics, and (iv) decompose complex prompts into a set of simple, atomic motion descriptions, each assigned to the subset of objects that participates in that motion.

\vspace{2mm}
\noindent \textbf{Input:} a sketch.

\vspace{2mm}
\noindent \textbf{Output:} the reasoning process, a prompt, and a list of simple decompositions:

\vspace{1mm}
\noindent \fcolorbox{blue!40}{blue!5}{\parbox{\dimexpr\linewidth-4mm\relax}{
\ttfamily instruction1: [object list 1]\\
...
}}

\end{tcolorbox}

\subsection{Instructions for Grid-based Localization}
\label{app:grid}

\begin{tcolorbox}[colback=white, 
                  colframe=black!70!white,
                  boxrule=0.8pt,
                  sharp corners,
                  width=\columnwidth,
                  left=3mm, 
                  right=3mm,
                  top=3mm,
                  bottom=3mm,
                  breakable,
                  enhanced,
                  drop fuzzy shadow,
                  fontupper=\footnotesize]

\noindent \textbf{You are a visual grounding assistant specialized in localizing objects within sketch images.} 

\vspace{1mm}

Given a rasterized sketch of resolution $256 \times 256$ and a list of target object names, your task is to localize these objects by reasoning over a $16 \times 16$ spatial grid overlaid on the image. The grid is indexed by column $x \in \{0, \ldots, 15\}$ and row $y \in \{0, \ldots, 15\}$, where cell $(x_0, y_0)$ corresponds to the top-left corner and cell $(x_{15}, y_{15})$ corresponds to the bottom-right corner. Your output must contain a brief natural-language justification of the identified cells, lists of all occupied grid cells, and the final localization of objects, where each value is normalized to $[0, 1000]$.

\vspace{2mm}
\noindent \textbf{Input:} a sketch, a prompt from previous stage, and an object list.

\vspace{2mm}
\noindent \textbf{Output:} the reasoning process, locations of objects:

\vspace{1mm}
\noindent \fcolorbox{blue!40}{blue!5}{\parbox{\dimexpr\linewidth-4mm\relax}{
\ttfamily object1: [x1, y1, w1, h1]\\
object2: [x2, y2, w2, h2]\\
...\\
objectN: ...
}}

\end{tcolorbox}

\section{Additional Qualitative Comparisons with State-of-the-Arts}

\begin{figure*}[t!]
    \centering
    \includegraphics[width=0.88\linewidth]{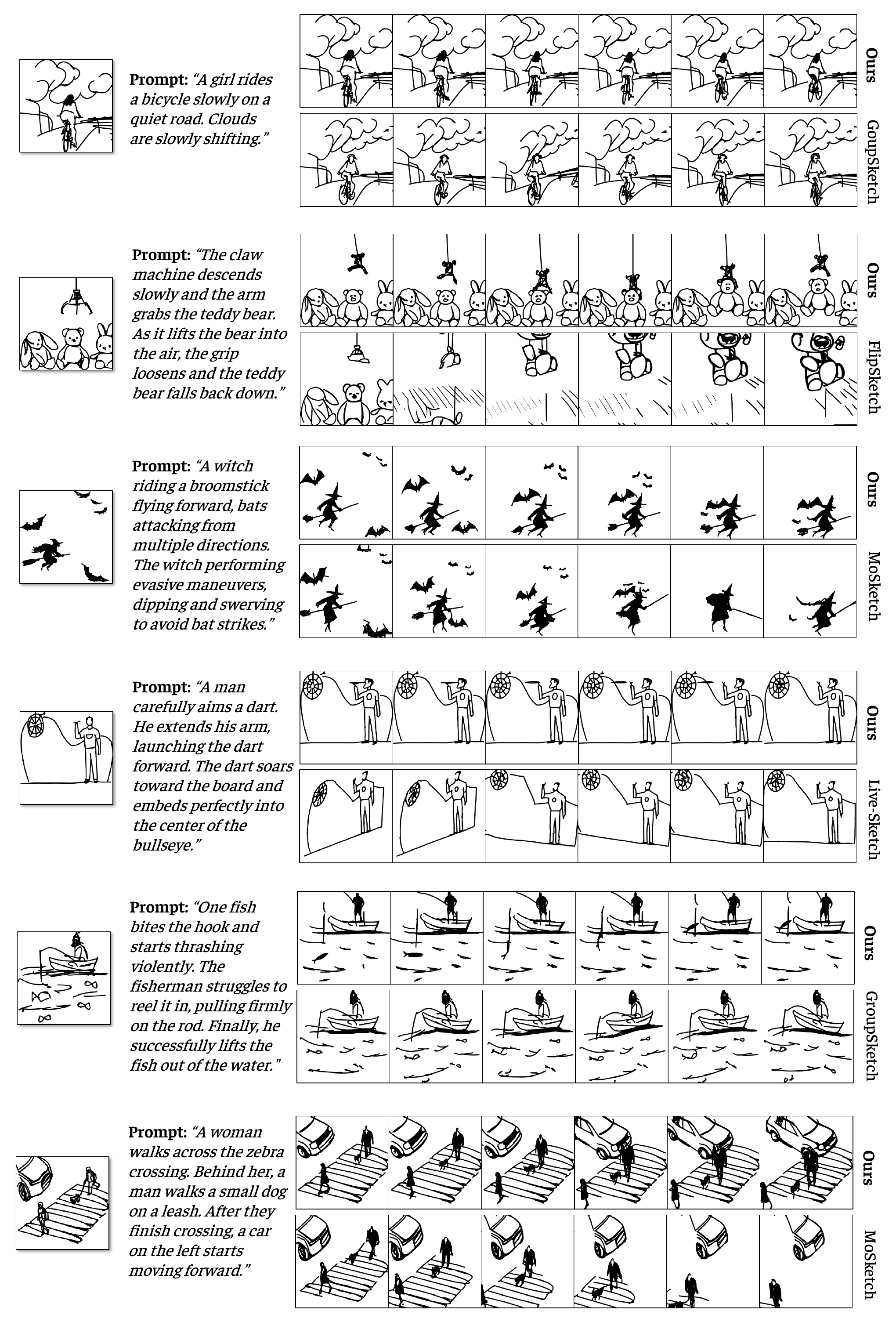}
    \caption{More qualitative comparisons with state-of-the-art methods.}
    \label{fig:comparison_1}
    % \vspace{3mm}
    % \includegraphics[width=\linewidth]{figures/video.pdf}
    % \vspace{-8mm}
    % \caption{Comparison with image-to-video methods. OmniScribble preserves sketch structure and vector appearance while generating plausible motions.}
    % \label{fig:comparison_2}
    % \vspace{-5mm}
\end{figure*}

Compared with prior sketch animation methods, our approach produces smoother and better coordinated motions while preserving object identities and the original vector structure (Fig.~\ref{fig:comparison_1}). 

% \begin{figure*}[t!]
%     \centering
%     \includegraphics[width=\linewidth]{figures/qualitative_comparison.pdf}
%     \vspace{-8mm}
%     \caption{Comparison with vector sketch animation methods. OmniScribble produces smoother and more coherent multi-object animations.}
%     \label{fig:comparison_1}
%     % \vspace{3mm}
%     % \includegraphics[width=\linewidth]{figures/video.pdf}
%     % \vspace{-8mm}
%     % \caption{Comparison with image-to-video methods. OmniScribble preserves sketch structure and vector appearance while generating plausible motions.}
%     % \label{fig:comparison_2}
%     % \vspace{-5mm}
% \end{figure*}

\section{Ablation Study}
\label{app:ablation}

\begin{figure*}[t!]
    \centering
    \includegraphics[width=\linewidth]{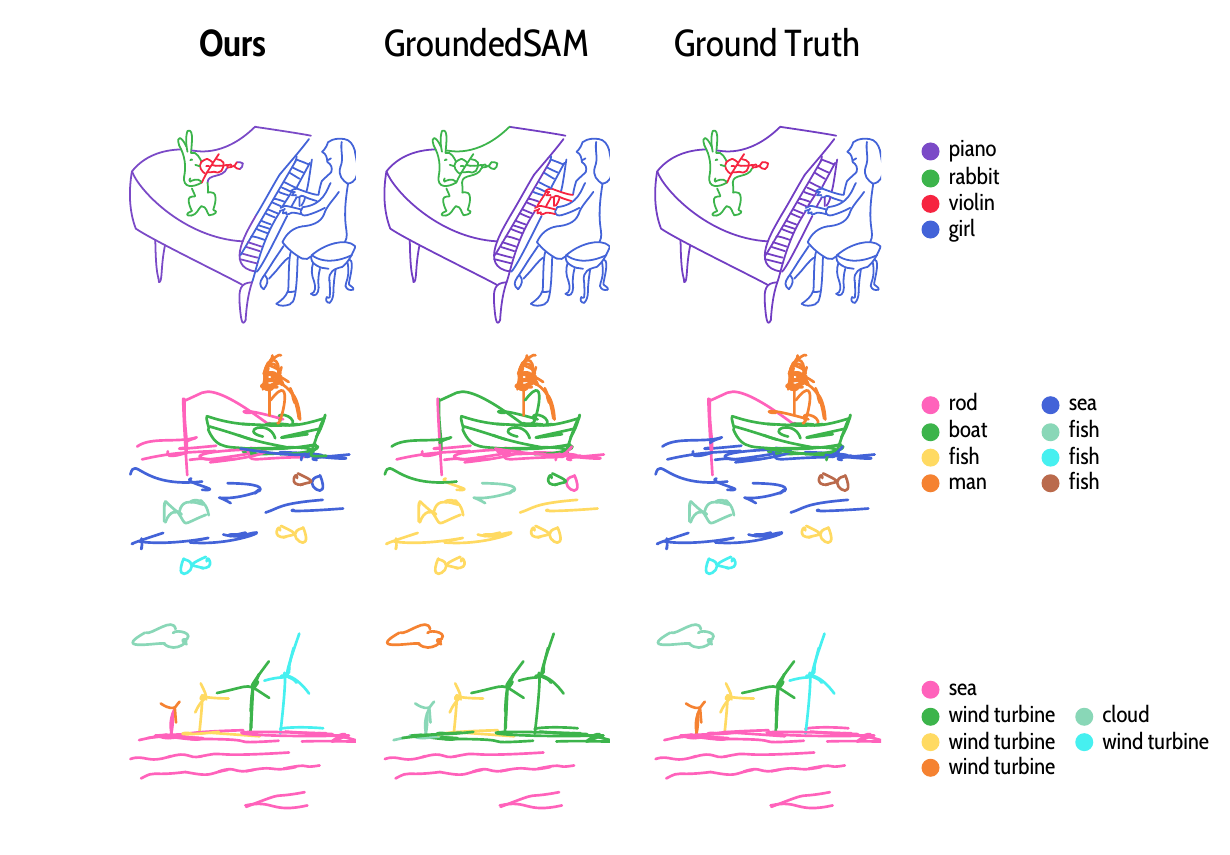}
    \vspace{-5mm}
    \caption{Qualitative comparisons of object localization methods on our dataset. GroundedSAM often produces noisy or semantically inconsistent object regions in sparse and ambiguous sketches, whereas our VLM-based localization yields object layers that more closely align with the ground truth.}
    \label{fig:segment_comparison}
\end{figure*}

\paragraph{Sketch Object Localization.}
\revise{
Tab.~\ref{tab:comparison_results} and Fig.~\ref{fig:segment_comparison} demonstrate that our grid-based localization strategy substantially outperforms GroundedSAM on sketch instance localization~\cite{ren2024grounded}, improving AP from 0.306 to 0.610 and AR from 0.378 to 0.755. The large performance gap suggests that detectors trained on natural images struggle with the sparse and abstract nature of sketches, often producing noisy boundaries and incorrect semantic assignments. In contrast, by leveraging VLM-based spatial reasoning, our method achieves more accurate and semantically consistent object localization without requiring task-specific training on sketch data.
}

\begin{table}[h]
\centering
\caption{Quantitative comparisons of object localization methods on our dataset.}
\vspace{-2mm}
\label{tab:comparison_results}
\resizebox{\columnwidth}{!}{%
\begin{tabular}{lcccc}
\toprule
Method & AR $\uparrow$ & AP $\uparrow$ & AP@50 $\uparrow$ & AP@75 $\uparrow$ \\
\midrule
GroundedSAM~\cite{ren2024grounded}    & 0.378 & 0.306 & 0.398 & 0.291 \\
\textbf{Grid-based Localization (Ours)}   & \textbf{0.755} & \textbf{0.610} & \textbf{0.762} & \textbf{0.602} \\
\bottomrule
\end{tabular}%
}
\end{table}

\paragraph{Object Completion.}

\begin{figure*}[t!]
    \centering
    \includegraphics[width=\linewidth]{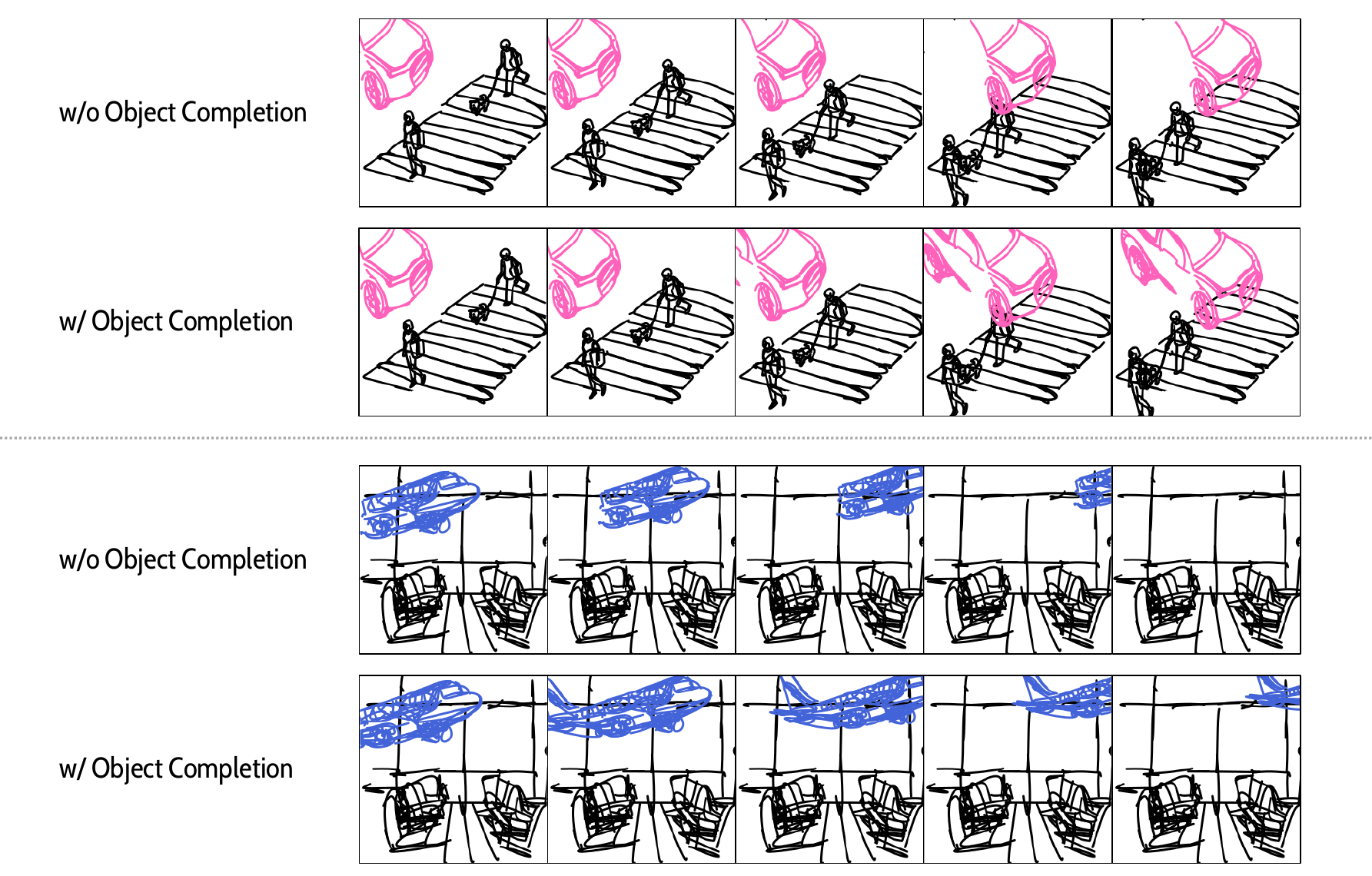}
    \vspace{-2mm}
    \caption{Effect of the proposed occlusion-aware object completion module. Without completion, hidden object geometry remains missing and becomes visible when objects move apart. Reconstructing the occluded regions before motion synthesis improves object permanence and produces more coherent animations.}
    \label{fig:inpainting}
\end{figure*}

\revise{
Fig.~\ref{fig:inpainting} shows that the proposed object completion module substantially improves the animation of occluded objects. By reconstructing missing structures prior to motion generation, our method produces more coherent and visually plausible animations than the variant without completion, demonstrating the importance of resolving occlusions before motion synthesis.
} 

\paragraph{Trajectory Initialization.}

\begin{figure*}[t!]
    \centering
    \includegraphics[width=\linewidth]{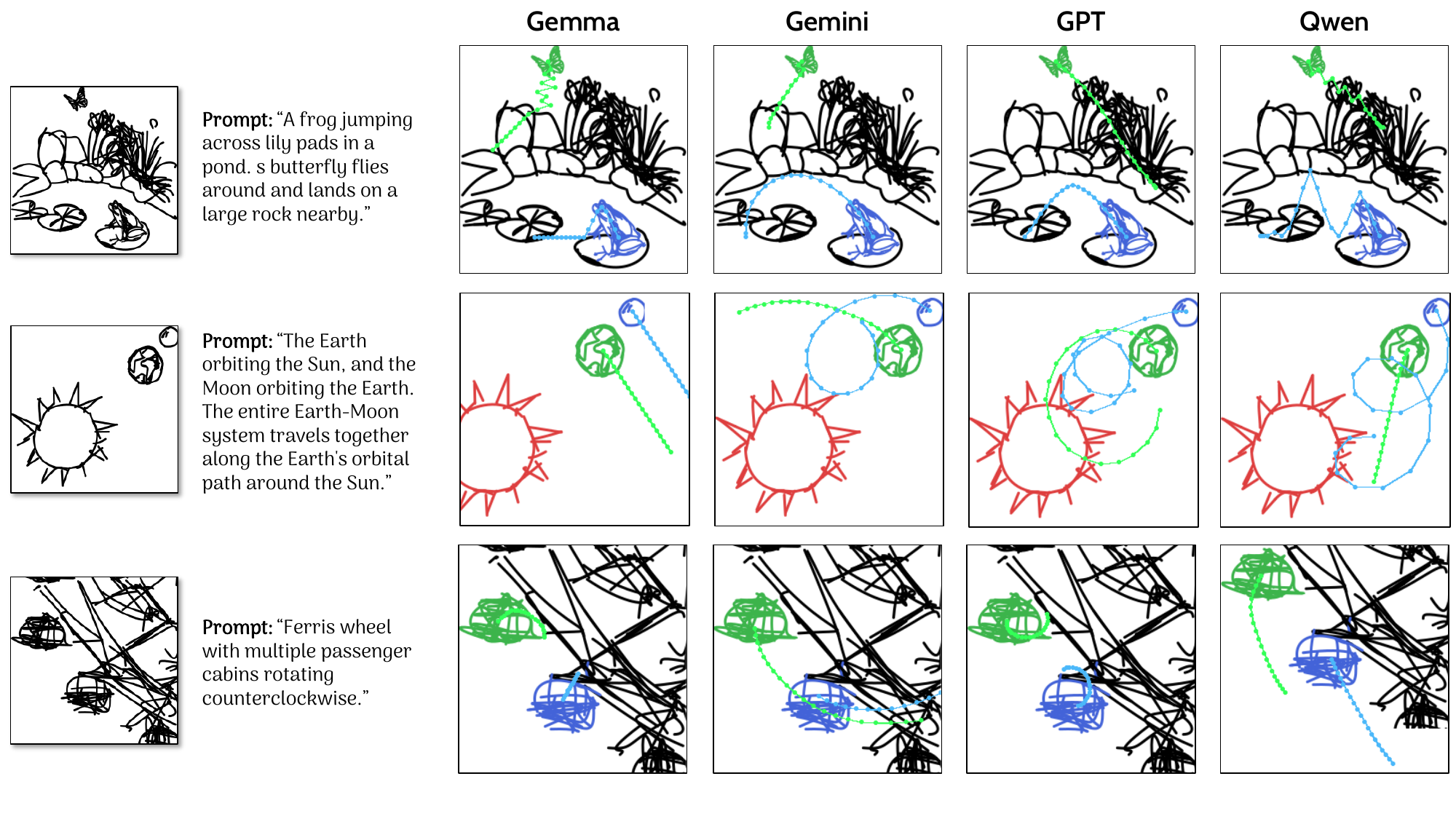}
    % \vspace{-5mm}
    \caption{Qualitative comparison of trajectories generated by different LLMs. Given the same sketch and motion prompt, the models exhibit varying abilities to infer motion logic.}
    \label{fig:trajectory}
\end{figure*}

\revise{
Fig.~\ref{fig:trajectory} compares trajectory priors generated by different LLMs (Gemma-4-26B, Gemini 3.5 Flash, GPT-5.5, and Qwen 3.7 Plus). While all models can infer simple motions, Gemini consistently produces more reasonable and semantically coherent trajectories, particularly for scenes involving multiple interacting objects and complex dynamics. This superior scene understanding provides stronger motion priors for subsequent optimization, leading to more plausible and coordinated animations. We therefore use Gemini 3.5 Flash as the motion planner. The model used for decomposition and localization in our pipeline is Gemma-4-12B.
} 

\paragraph{Sensitivity Analysis of
$\lambda_{\mathrm{accel}}$.}

%\response
% We agree and have added a one-factor sensitivity study using
% $\lambda_{\max}\in\{0,0.0025,0.005,0.01,0.02,0.04\}$ while keeping the warm-up, ramp, prompts, seeds, and all other hyperparameters
% fixed. We report T2V Alignment, S2V Consistency, and Motion Smoothness as mean$\pm$standard deviation over 30 sketches and 3 random seeds. The results show [XX]. We therefore retain
% $\lambda_{\max}=0.01$ as [XX].

In experiments, the regularization weight is initialized at zero,
linearly increased to $\lambda_{\max}=0.01$, and kept fixed at 0.01 after
the ramp period. The ablation study provides
an endpoint comparison between removing acceleration regularization
($\lambda_{\max}=0$) and our default setting ($\lambda_{\max}=0.01$).
Removing the regularizer decreases T2V Alignment from {0.202} to
{0.189}, S2V Consistency from {0.949} to {0.943},
and Motion Smoothness from {0.976} to {0.961}. These results support the benefit of acceleration regularization, although
we acknowledge that $\lambda_{\max}=0.01$ may not be a globally optimal value. We therefore avoid making such an optimality claim
and regard a broader hyperparameter sensitivity analysis as a limitation
of the current evaluation.

\section{Failure Cases}

\begin{figure*}[t!]
    \centering
    \includegraphics[width=\linewidth]{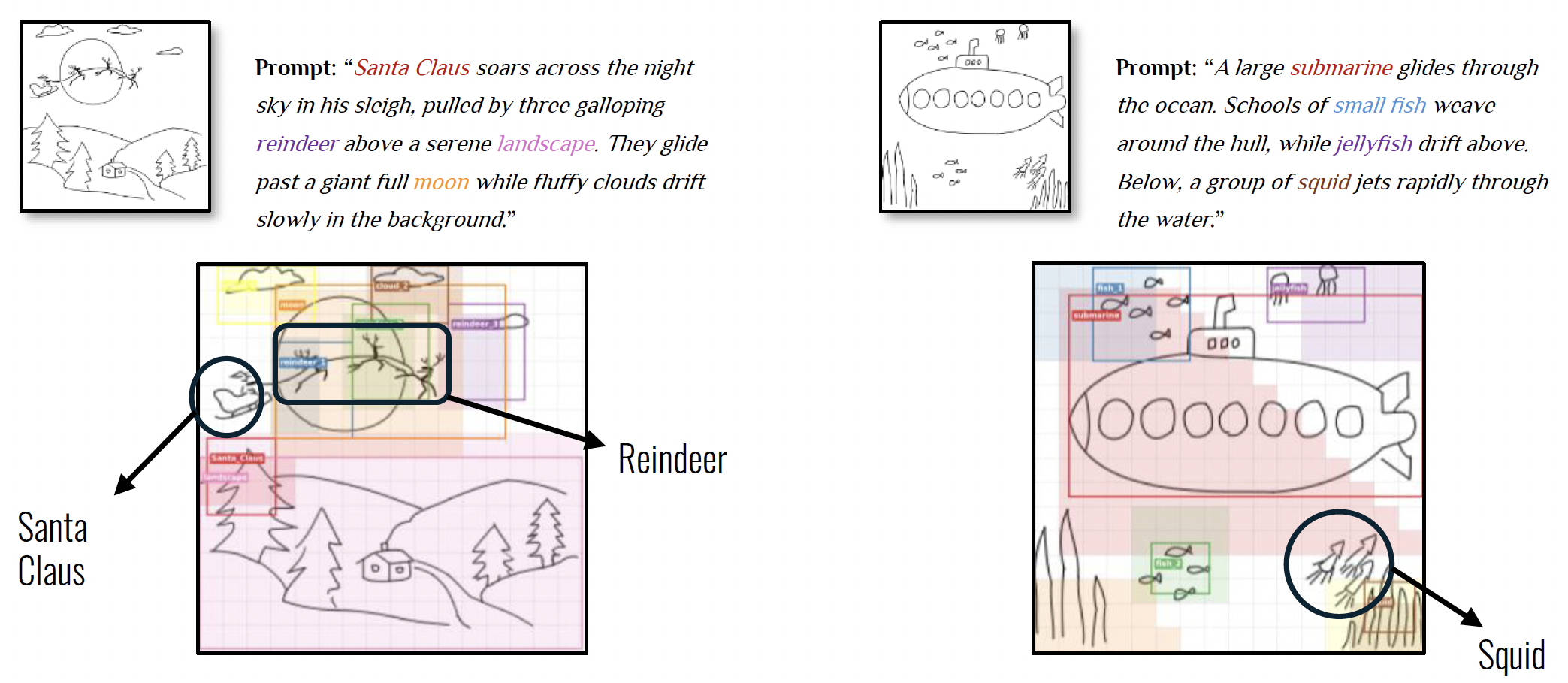}
    \caption{Failure cases in localizing target objects can \airevise{result} in degraded animation quality for the affected objects.}
    \label{fig:failure}
\end{figure*}

Despite the strong overall performance of OmniScribble, several limitations remain. For highly abstract or ambiguous sketches, the VLM may fail to accurately localize target objects (Fig.~\ref{fig:failure}), resulting in degraded animation quality for the affected objects. In addition, the quality of the generated animation depends on the initial keyframe trajectories predicted by the VLM (Fig.~\ref{fig:trajectory}); errors in these trajectories cannot be fully corrected during optimization. Furthermore, highly articulated or contact-rich motions remain challenging for the current representation. The stroke-assignment rule may also leave parts of a moving object in the static background layer when its strokes extend outside the predicted mask; we have not yet measured how often this happens. Finally, large translations or rotations may introduce slight distortions in stroke geometry. Although the Reference-based Drift Penalty alleviates this effect, preserving sketch fidelity while allowing large motion remains a challenging trade-off.

\section{Notes on Reported Results}
\label{app:notes}

\paragraph{Changes with respect to earlier versions.} All quantitative results in the main paper were recomputed after we fixed a sign error in our implementation of the reference-based drift-penalty gradient (Eq.~(10) of the main paper). This error caused the full model to lose S2V Consistency to the ablated variants in the earlier version. Earlier numbers obtained with the faulty implementation should not be compared with the current ones. We also expanded our benchmark from 30 to 60 sketches, retaining all 30 sketches from the original benchmark as a subset of the expanded benchmark. No hyperparameters or model components were changed apart from the correction of the sign error.

\paragraph{Benchmark used in each table.} Table~1 (main paper) reports results on our 60 new sketches and on the 60 sketches of the MoSketch benchmark. The ablation in Table~2 (main paper) uses our 60-sketch benchmark; its full-model row is identical to the corresponding row of Table~1. Results for MoSketch on its own benchmark are copied from the original MoSketch paper. Accordingly, these results should be interpreted as reported baseline results, not as results obtained under our reimplementation or experimental setup.

{
    \small
    \bibliographystyle{ieeenat_fullname}
    \bibliography{ref}
}

\end{document}